\pdfoutput=1
\documentclass[letterpaper]{article}
\usepackage[preprint]{aaai2027}
\copyrighttext{Preprint. Accepted to the 41st AAAI Conference on Artificial Intelligence (AAAI 2027). This extended version includes the full supplementary material.}
\usepackage[hyphens]{url}
\usepackage{graphicx}
\usepackage{natbib}
\usepackage{caption}
\usepackage{booktabs}
\usepackage{amsmath}
\usepackage{amssymb}

\title{Beyond the Final Surface: Recovering Construction Elements from Point Clouds}
\author{
    Xiangtai Yang,
    Hao Deng\thanks{Project lead.},
    Shaoyi Du\thanks{Corresponding author.}
}
\affiliations{
    State Key Laboratory of Human-Machine Hybrid Augmented Intelligence,\\
    Institute of Artificial Intelligence and Robotics, Xi'an Jiaotong University\\
    yangxiangtai@stu.xjtu.edu.cn, denghao293@stu.xjtu.edu.cn, dushaoyi@xjtu.edu.cn
}

\begin{document}

\makeatletter
\def\@fnsymbol#1{\ensuremath{\ifcase#1\or \dagger\or *\or \ddagger\or \mathsection\or \mathparagraph\or \|\or **\or \dagger\dagger\or \ddagger\ddagger \else\@ctrerr\fi}}
\makeatother
\maketitle

\begin{abstract}
Parametric CAD models describe objects through geometric operations that can be executed and modified, so recovering them from point clouds sampled on the final surface requires more than reconstructing the observed surface alone. Boolean operations may disconnect evidence of one operation and bring surfaces from different operations into contact, so connected surface regions do not reliably indicate the construction elements underlying the model. We formulate CAD reverse engineering as construction element recovery: each element couples the membership of sampled boundary points with executable parameters comprising a local frame, cross-sectional profile, forward and backward extents, Boolean operation, and execution order. To recover these elements, we predict attractive and repulsive affinities over a candidate graph to associate distributed boundary points with element supports. We train the affinity model with a structured objective that emphasizes the affinity errors most likely to corrupt an entire support. An element encoder and parameter decoders then recover each element's parameters from its support before CAD reconstruction. On Fusion 360 Gallery, structured supervision reduces fragmentation count from $16.35$ to $2.67$ and improves solid IoU from $69.05\%$ to $71.82\%$, with a modest increase in merge impurity. On DeepCAD, our method achieves $83.2\%$ solid IoU. These results support construction elements as effective recovery units for executable CAD reconstruction.
\end{abstract}

\begin{links}
    \small\mathchardef\UrlBreakPenalty=10000\mathchardef\UrlBigBreakPenalty=10000
    \link{Code}{https://github.com/YangXiangtai/BeyondTheFinalSurface}
    \link{Project page}{https://yangxiangtai.github.io/BeyondTheFinalSurface}
\end{links}

\section{Introduction}

Parametric CAD models describe solids through construction operations rather than through boundary geometry alone. Sketch profiles, geometric extents, and Boolean operations specify how a CAD kernel builds a solid, and retaining these quantities supports later editing and reuse \citep{wu2021deepcad,uy2022point2cyl}. CAD reverse engineering therefore aims to recover not only the final shape, but also the construction elements and parameters that can reproduce it. For point clouds, this is challenging because the input only samples the final surface and does not directly reveal which sampled points belong to each element or which parameters are needed to instantiate and combine those elements.

\begin{figure}[t]
    \centering
    \includegraphics[width=\columnwidth]{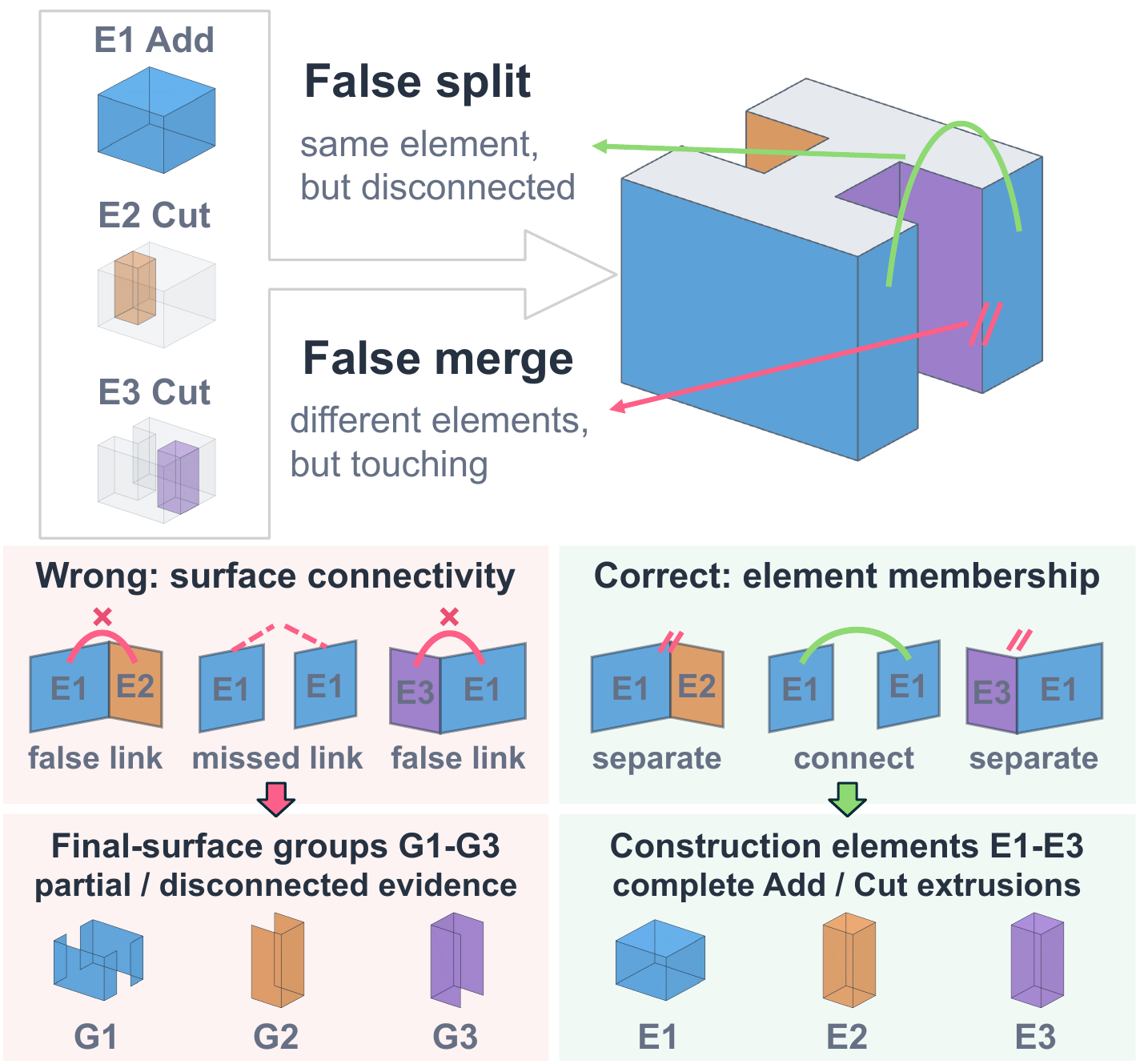}
    \caption{Construction elements are not determined by final-surface connectivity. In this illustrative example, E1--E3 denote complete Add/Cut construction elements, while G1--G3 denote the surface groups observed on the final surface after Boolean composition. Evidence from one element may be disconnected, whereas adjacent surface groups may belong to different elements.}
    \label{fig:teaser}
\end{figure}

The main challenge is that Boolean composition obscures element membership. It may remove portions of an earlier element or create contact between surfaces from different elements. Consequently, grouping the final surface by connectivity can split one element's surviving boundary points or combine points from different elements, as illustrated in Figure~\ref{fig:teaser}. Thus, surface connectivity is neither necessary nor sufficient for recovering the construction units of a CAD model.

Existing methods provide useful geometric or program-level descriptions, but they do not directly resolve this point-assignment problem. Point assignment and reconstruction approaches estimate extrusion geometry from sampled points \citep{uy2022point2cyl,ren2022extrudenet,li2023secad}, while program models decode command sequences \citep{dupont2024transcad,khan2024cadsignet,rukhovich2025cadrecode}. Geometric methods can fit local regions or assign points to primitives, but may miss points left elsewhere on the solid by the same operation. Program methods can produce executable syntax, but the predicted operations are not necessarily grounded in the remaining boundary points. Neither description alone specifies which distributed boundary samples should jointly constrain the completion of one construction element.

In this work, we formulate CAD reverse engineering as construction element recovery. We use a \emph{construction element} to denote a recovered CAD feature together with membership assignments for sampled boundary points and executable parameters. Its \emph{support} is the set of input points assigned to the element, while its parameters comprise a local frame, forward and backward extents, profile, Boolean operation, and execution order. Separating the support over sampled boundary points from executable parameters allows disconnected boundary points to constrain one element before its missing geometry is completed.

To address the support ambiguity caused by Boolean composition, we recover construction elements in two stages. First, we infer element supports from pairwise affinities over a candidate graph. Attractive affinities connect sampled points that belong to the same element, including points separated by Boolean modification, while repulsive affinities impose mutex constraints across different elements. Because even a few wrong affinities can alter the resulting support partition \citep{turaga2009malis}, we train the affinity model with a structured objective focused on these critical decisions. Second, an element encoder and parameter decoders recover the frame, extents, profile, Boolean operation, and execution order of each element, after which a CAD kernel composes them. On Fusion 360 Gallery, structured supervision reduces fragmentation count from $16.35$ to $2.67$ and improves solid IoU from $69.05\%$ to $71.82\%$ relative to edge-wise supervision. The complete system obtains the best solid IoU among the compared methods on both Fusion 360 Gallery and DeepCAD.

In summary, our contributions are:
\begin{itemize}
    \item We identify the mismatch between surface connectivity and element membership after Boolean composition, and introduce construction elements as recovery units linking boundary supports and executable parameters.
    \item We recover element supports via attractive and repulsive affinities on a candidate graph with structured supervision targeting critical split and merge errors.
    \item We couple support recovery with parameter decoding and CAD execution, achieving strong solid accuracy, element geometry, and perturbation robustness on Fusion 360 Gallery and DeepCAD.
\end{itemize}

\begin{figure*}[t]
    \centering
    \includegraphics[width=\textwidth]{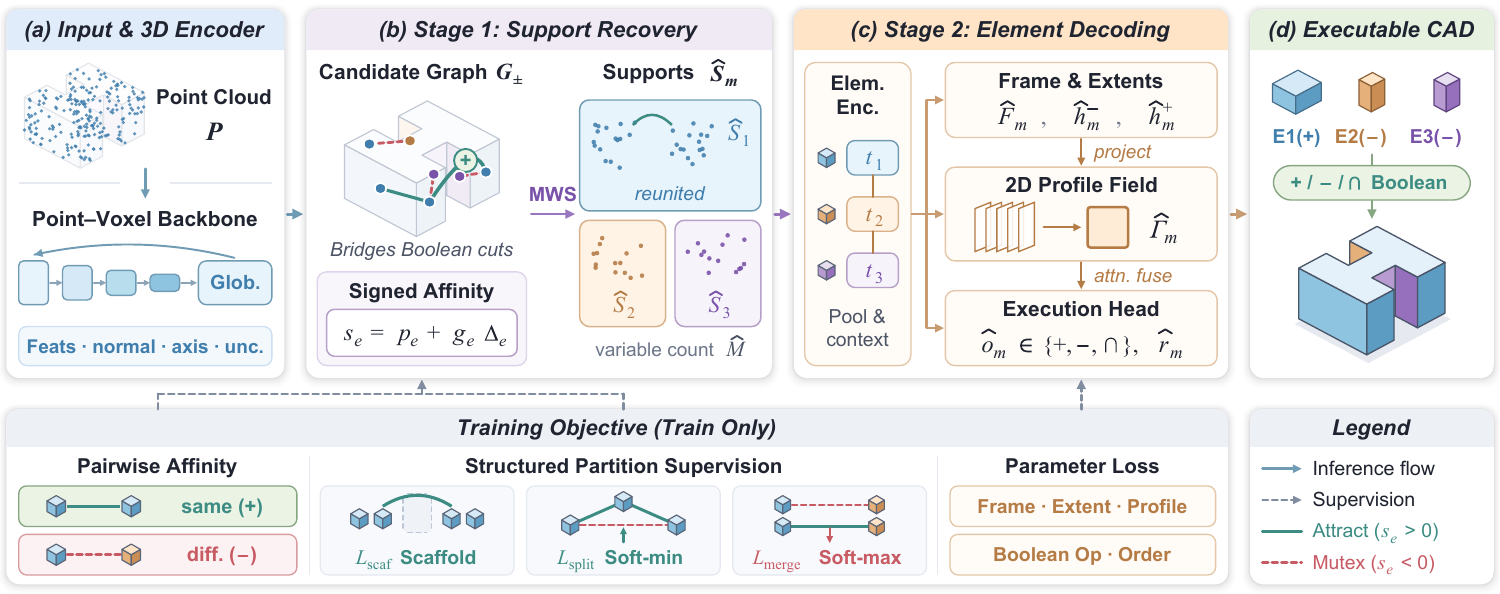}
    \caption{Overview of construction element recovery. (a) Point-voxel encoding extracts 3D features and cues. (b) Stage~1 bridges Boolean cuts via signed affinities and Mutex Watershed (MWS). (c) Stage~2 decodes frames, extents, projected 2D profiles, and Boolean order for (d) Boolean CAD execution. Dashed paths show training-only supervision.}
    \label{fig:method}
\end{figure*}

\section{Related Work}

\paragraph{Surface, primitive, and element recovery.}
Early reverse-engineering methods fit analytic primitives, parametric patches, or B-spline surfaces to point clouds \citep{Li_2019_CVPR,Sharma_2020}. Later works move toward extrusion-based CAD structure. Point2Cyl predicts point assignments, normals, base/barrel labels, and extrusion parameters before fitting implicit profiles \citep{uy2022point2cyl}. ExtrudeNet and SECAD-Net assemble latent or parametric extrusions under reconstruction losses \citep{ren2022extrudenet,li2023secad}, while MiCADangelo recovers constrained sketch-extrude models via cross-section reasoning \citep{karadeniz2025micadangelo}. Recent methods further infer analytic sketch primitives or line, arc, and circle commands after decomposing inputs into extrusion sets \citep{ma2026point2primitive,wang2025point2skh}. However, they do not model nonlocal affinities across Boolean cuts; we instead learn signed affinities with structured supervision and decode continuous profiles.

\paragraph{Relational and structured prediction.}
Recovering CAD construction elements can be viewed as grouping sampled boundary points into instances. Point-cloud representation and primitive segmentation methods organize surface geometry via learned features, pairwise decisions, or boundary cues \citep{Huang_2021_ICCV,Yan_2021_ICCV,deng2024linnet,Fang_2025}. General instance-level approaches further apply learned queries with bipartite matching or pairwise-affinity grouping \citep{DBLP:conf/eccv/CarionMSUKZ20,DBLP:conf/cvpr/WangYHN18,DBLP:conf/iccv/GaoSWZYYH19}. In CAD, CADOps-Net learns operation types and steps from B-Reps, while SpelsNet segments points under B-Rep graph supervision \citep{dupont2022cadops,cherenkova2024spelsnet}. Yet generic instance partitions do not guarantee supports suitable for parameter decoding and Boolean execution. We instead predict signed affinities over surviving boundary points and optimize them directly for element-level support topology.

\paragraph{Program and B-Rep recovery.}
Another line of work recovers executable CAD programs or boundary representations. DeepCAD represents a model as a sequence of sketch and extrusion commands \citep{wu2021deepcad}, TransCAD refines hierarchical sketch primitives \citep{dupont2024transcad}, CAD-SIGNet conditions autoregressive command prediction on point features and intermediate sketches, and CAD-Diffuser denoises multimodal sequence tokens \citep{khan2024cadsignet,ma2024caddiffuser}. Recent methods further leverage part guidance, 2D-to-3D projection and alignment, language models, or reinforcement learning for 3D geometric and CAD reasoning \citep{yang2024pscad,NEURIPS2025_8d537430,deng2026pi2,Ding_2026,rukhovich2025cadrecode,li2025cadllama,kolodiazhnyi2025cadrille}. These methods recover executable syntax and can supervise command order when source histories are available. Structured B-Rep methods instead recover or generate surfaces and topology via chain complexes or diffusion \citep{DBLP:journals/tog/GuoLPLTG22,xu2024brepgen,guo2025brepgiff}, while Point2CAD \citep{liu2024point2cad} and Split-and-Fit \citep{liu_sig24} fit final-surface B-Reps via neural surfaces and Voronoi partitioning; in contrast, we recover executable construction elements for feature-level editing and Boolean re-execution.

\section{Method}

Our objective is to recover construction elements from a point cloud sampled on the final CAD surface (Figure~\ref{fig:method}). We formulate each element as a boundary support coupled with executable parameters, partition supports via signed affinities with structured supervision, and decode element parameters for deterministic CAD composition.

\subsection{Construction Element Formulation}

\paragraph{Element representation.}
A construction element is only partially visible in the input point cloud, because Boolean composition may remove boundary points associated with it or split them into disconnected pieces. We therefore model each element with two complementary parts in a single recovery target: a (possibly disconnected) \emph{support} over sampled boundary points and the executable parameters needed to instantiate and compose it. Let $\mathcal{P}=\{\mathbf{x}_i\}_{i=1}^{N}$ be points sampled from the final surface of a CAD solid. A recovery network $F_\theta$, parameterized by $\theta$, predicts a set of construction elements:
\begin{equation}
\begin{aligned}
F_{\theta}(\mathcal{P}) &= \widehat{\mathcal{E}}=\{\widehat E_m\}_{m=1}^{\widehat M},\\
\widehat E_m &= (\widehat{\mathcal{S}}_m,\widehat\Theta_m),\\
\widehat\Theta_m &= (\widehat{\mathcal{F}}_m,\widehat h_m^{-},\widehat h_m^{+},\widehat\Gamma_m,\widehat o_m,\widehat r_m),
\end{aligned}
\label{eq:task}
\end{equation}
where $\widehat M$ is the number of recovered elements, $\widehat{\mathcal S}_m\subseteq\mathcal P$ is the support of element $m$, and $\widehat\Theta_m$ is its executable parameter tuple. Its local frame $\widehat{\mathcal{F}}_m$ and nonnegative extents $(\widehat h_m^{-},\widehat h_m^{+})$ along the negative and positive axis directions place the element in 3D. The 2D \emph{profile} $\widehat\Gamma_m$ defines its cross section (realized as a parametric \emph{sketch} on the sketch plane), while the Boolean operation $\widehat o_m$ and order score $\widehat r_m$ specify composition; sorting $\widehat r_m$ yields the execution order.

Following the benchmark's sketch-extrude decomposition, we seek a compatible execution rather than a unique history: element metrics compare against a reference decomposition, whereas solid metrics credit any equivalent CAD program. Operations without visible boundary support are unidentifiable from $\mathcal{P}$ and excluded.

\subsection{Recovering Supports with Pairwise Affinities}

Local surface adjacency is insufficient for support recovery because Boolean-induced gaps can separate boundary points that should be considered jointly. We therefore cast support recovery as affinity prediction on a sparse candidate graph.

\paragraph{Candidate affinity graph.}
To partition sampled boundary points into element supports, we construct a sparse candidate affinity graph with occupied surface voxels serving as nodes:
\begin{equation}
\mathcal{G}_{\pm}=(\mathcal{V},\mathcal{A}_r),\quad \mathcal{A}_r=\bigl\{\{u,v\}:\|\mathbf{z}_u-\mathbf{z}_v\|_2\le r\bigr\},
\label{eq:affinity_graph}
\end{equation}
where $\mathbf z_u$ is the spatial coordinate of node $u$, and $r$ is the candidate radius. The graph provides the affinity predictor with candidate bridges across Boolean-induced gaps, rather than restricting it to locally connected points. Supervision from annotated element membership turns these candidate edges into same-element ($y_e=1$) or different-element ($y_e=0$) training pairs. At inference, positive affinity logits attract points into the same support, whereas negative logits impose mutex constraints against grouping different elements.

\paragraph{Hierarchical point-voxel encoding.}
Reliable support partitioning requires features sensitive to local surface geometry yet aware of the whole CAD model. We encode $\mathcal{P}$ on a multiscale sparse voxel hierarchy with a global bottleneck that summarizes object-level context and propagates it back to each occupied surface voxel. To capture scale and sampling quality, link features incorporate normalized position, local point/voxel density, and predicted uncertainty, while auxiliary surface normals and unoriented axes provide orientation cues that distinguish same-element membership from incidental contact.

\paragraph{Affinity prediction.}
To make pairwise decisions robust, we combine a local affinity prior with a learned residual over $\mathcal{A}_r$. For locally connected pairs $\mathcal A_{\mathrm{local}}\subseteq\mathcal A_r$, a local head outputs an initial logit $p_e$ (zero for $e\notin\mathcal A_{\mathrm{local}}$), and graph message passing uses the hierarchical features and geometric cues to predict a signed residual $\Delta_e$:
\begin{equation}
s_e=p_e+g_e\Delta_e,
\label{eq:affinity_logit}
\end{equation}
where $g_e=\sigma(\gamma_e-u_e)$ gates the residual via a learned edge logit $\gamma_e$ and average endpoint uncertainty $u_e$. The prior anchors reliable local features, the residual lets object-level context override misleading local adjacency, and $g_e$ attenuates corrections over uncertain geometry.

\paragraph{Mutex watershed support partitioning.}
The affinity logits are pairwise, whereas the recovery target requires a partition of sampled boundary points into element supports. We therefore use Mutex Watershed~\citep{wolf2021mutex} to convert the predicted candidate graph into element-level components:
\begin{equation}
\widehat{\mathcal{C}}=\mathrm{MWS}(\mathcal{G}_{\pm},\{s_e\})=\{\widehat{\mathcal C}_m\}_{m=1}^{\widehat M},
\label{eq:mws}
\end{equation}
where each component $\widehat{\mathcal C}_m$ induces a recovered point support $\widehat{\mathcal{S}}_m$. MWS processes edges in descending $|s_e|$ order: positive edges merge components unless blocked by an active mutex constraint, while negative edges record mutex constraints, producing variable-count supports without seeds or a preset count.

\subsection{Structured Supervision for Element Partitions}

Element supports depend on the joint consistency of their affinities: even when most links are correct, a single strong false mutex can separate points that belong together, while a false attraction can add points from another element to a support \citep{turaga2009malis}. We therefore optimize the most consequential internal and cross-element affinities rather than treating all edge errors as equally important.

\paragraph{Support scaffold construction.}
To focus supervision on the sparse bridges needed to connect a disconnected support, we select a set of candidate links as a \emph{bridge scaffold}. For each annotated element $m$, we decompose its occupied surface voxels into 6-neighbor connected components and build a graph $\mathcal{H}_m$ over these components. Two support components are connected only when a candidate link between them exists in the candidate affinity graph. We retain the shortest such link $e_{ab}^{*}$ for each component pair and use its squared length as the edge weight. A minimum spanning forest then selects connections that join each reachable group of components without redundant links:
\begin{equation}
\mathcal{T}_m=\bigl\{e_{ab}^{*}:\{a,b\}\in\operatorname{MSF}(\mathcal{H}_m)\bigr\}.
\label{eq:scaffold}
\end{equation}
The selected voxel links $\mathcal{T}_m$ receive additional positive supervision. We construct the scaffolds from element annotations during training only.

\paragraph{Split and merge supervision.}
Scaffold supervision covers only selected bridges and does not control the remaining logit distribution. We therefore add two complementary penalties over within- and between-element affinities:
\begin{equation}
\begin{aligned}
\mathcal{L}_{\mathrm{struct}} &= \lambda_S\mathcal{L}_{\mathrm{scaf}} + \lambda_A\mathcal{L}_{\mathrm{split}} + \lambda_B\mathcal{L}_{\mathrm{merge}},\\
\mathcal{L}_{\mathrm{scaf}} &= \operatorname{mean}_m\!\Bigl(\tfrac{1}{|\mathcal{T}_m|}\!\sum_{e\in\mathcal{T}_m}\!\phi(\mu_S - s_e)\Bigr),\\
\mathcal{L}_{\mathrm{split}} &= \operatorname{mean}_m\,\phi\!\bigl(\mu_A - \operatorname{smin}_{\tau}(\mathcal{W}_m)\bigr),\\
\mathcal{L}_{\mathrm{merge}} &= \operatorname{mean}_{\{m,n\}}\,\phi\!\bigl(\mu_B + \operatorname{smax}_{\tau}(\mathcal{D}_{mn})\bigr),
\end{aligned}
\label{eq:structured_objective}
\end{equation}
where $\phi=\operatorname{softplus}$, $\mathcal{W}_m$ and $\mathcal{D}_{mn}$ denote the within-element and between-element affinity-logit sets, and $\operatorname{smin}_{\tau}(S)=-\tau\log\bigl(\frac{1}{|S|}\sum_{s\in S}e^{-s/\tau}\bigr)$ (with $\operatorname{smax}_{\tau}(S)=-\operatorname{smin}_{\tau}(-S)$) are normalized log-mean-exp extrema over valid elements or pairs. Thus $\mathcal{L}_{\mathrm{split}}$ raises the weakest internal links above margin $\mu_A$ while $\mathcal{L}_{\mathrm{merge}}$ pushes the strongest cross-element links below $-\mu_B$. Stage~1 optimizes $\mathcal{L}_{\mathrm{struct}}$ jointly with pairwise edge BCE (balanced with cross-element boundary terms), local-prior consistency, and auxiliary normal, axis, and uncertainty losses.

\subsection{Element Parameter Decoding and CAD Execution}

Conditioned on the recovered supports, we infer each element's geometry, Boolean operation, and execution order before CAD composition.

\paragraph{Parameter estimation from recovered supports.}
An element encoder aggregates multiscale geometry features and geometric cues within each recovered support and exchanges object-level context across elements; dedicated decoders then predict each element's frame, extents, and profile. For profile estimation, given the predicted plane center $\widehat{\mathbf{c}}_m$ and in-plane basis $(\widehat{\mathbf{u}}_m,\widehat{\mathbf{v}}_m)$, each support point $\mathbf{x}_i\in\widehat{\mathcal{S}}_m$ is projected to:
\begin{equation}
\mathbf{q}_{im}=\rho_m^{-1}\begin{bmatrix}\widehat{\mathbf{u}}_m^{\top}\\ \widehat{\mathbf{v}}_m^{\top}\end{bmatrix}(\mathbf{x}_i-\widehat{\mathbf{c}}_m),
\label{eq:profile_projection}
\end{equation}
where $\mathbf{q}_{im}$ is the normalized 2D coordinate on the sketch plane and $\rho_m$ normalizes profile scale. Removing axial displacement aligns points from different depths on one 2D domain. An eight-slice completion module aggregates these projected features along the extrusion axis---randomly masking two slices during training to simulate Boolean occlusions---to predict a dense 2D inside-probability field, refined by a smooth, fold-preventing (positive-Jacobian) 2D velocity-field deformation before contour extraction.

To compose the recovered elements into one CAD solid, an execution head fuses each element token, pooled profile token, and geometric parameters via cross-element self-attention to jointly predict the Add, Cut, or Intersect operation and order score $\widehat r_m$. Stage~2 trains frame and extent regression alongside BCE+Dice profile supervision, class-weighted cross-entropy over Boolean operations, and pairwise softplus ranking over unambiguous order pairs (masking ties and ambiguous source pairs); sorting $\widehat r_m$ yields a compatible execution order.

\begin{table*}[t]
\centering
{
\small
\setlength{\tabcolsep}{2.3pt}
\begin{tabular*}{\textwidth}{@{\extracolsep{\fill}}lccccc@{\hspace{8pt}}ccccc@{}}
\toprule
Method & \multicolumn{5}{c}{\textbf{Fusion 360 Gallery}} & \multicolumn{5}{c}{\textbf{DeepCAD}} \\
\cmidrule(lr){2-6}\cmidrule(lr){7-11}
& CD$\downarrow$ & ECD$\downarrow$ & NC$\uparrow$ & IoU$\uparrow$ & IR$\downarrow$
& CD$\downarrow$ & ECD$\downarrow$ & NC$\uparrow$ & IoU$\uparrow$ & IR$\downarrow$ \\
\midrule
\multicolumn{11}{l}{\textit{CAD sequence recovery}} \\
DeepCAD & 89.2 & -- & -- & 39.9 & 25.2 & 9.64 & -- & -- & 46.7 & 7.1 \\
TransCAD & 33.4 & -- & -- & 60.2 & 2.4 & 4.51 & -- & -- & 65.5 & 1.1 \\
CAD-Diffuser & 3.85 & -- & -- & 63.2 & 1.7 & 3.02 & -- & -- & 74.3 & 1.5 \\
CAD-SIGNet$^\ast$ & 0.56 & 4.14 & -- & 65.6 & 1.6 & 0.28 & 0.74 & -- & 77.6 & \textbf{0.9} \\
MiCADangelo & 0.48 & 2.66 & -- & 68.7 & 3.2 & \textbf{0.20} & \textbf{0.46} & -- & 80.6 & 2.6 \\
\midrule
\multicolumn{11}{l}{\textit{Element and primitive recovery}} \\
Point2Cyl & 4.18 & 0.77 & 0.769 & 67.5 & 3.2 & 4.27 & 1.03 & 0.819 & 73.8 & 3.9 \\
ExtrudeNet & 4.95 & 0.81 & 0.809 & 37.3 & 25.0 & 3.37 & 0.96 & 0.849 & 40.3 & 25.3 \\
SECAD-Net & 4.32 & 0.68 & 0.813 & 69.0 & 7.5 & 3.65 & 0.87 & 0.861 & 72.9 & 7.7 \\
\textbf{Ours}
& \textbf{0.37} & \textbf{0.55} & \textbf{0.856} & \textbf{71.8} & \textbf{0.6}
& 0.21 & 0.53 & \textbf{0.902} & \textbf{83.2} & 1.9 \\
\bottomrule
\end{tabular*}
}
\caption{Executable CAD reconstruction on Fusion 360 Gallery and DeepCAD. CD is reported at $\times10^3$, ECD at $\times10^2$, and IoU and IR as percentages. Lower CD, ECD, and IR and higher NC and IoU indicate better reconstruction. The asterisk marks the multi-candidate CAD-SIGNet setting described in the text.}
\label{tab:final-cad}
\end{table*}

\paragraph{CAD solid reconstruction.}
To instantiate the recovered elements, the predicted inside field is thresholded at $0.5$ and vectorized via marching squares, rejecting open, border-truncated, or degenerate contours and separating closed outer and hole loops by containment to handle non-convex and multi-component profiles. Mapping these loops to their predicted sketch planes, extruding over the forward and backward extents, and executing the Boolean sequence in Open CASCADE yields the reconstructed CAD solid.

\section{Experiments}
\label{sec:experiments}

We evaluate construction element recovery on final CAD solids, element assignment and geometry, support-partitioning ablations, and robustness.

\subsection{Experimental Setup}

\paragraph{Datasets and evaluation.}
We evaluate on the test sets of Fusion 360 Gallery and DeepCAD \citep{DBLP:journals/tog/WillisPLCDLSM21,uy2022point2cyl,wu2021deepcad}, which provide executable reference CAD solids; Fusion 360 Gallery additionally supplies dense point-level element annotations for evaluating point assignment, partition structure, and element geometry.

\paragraph{Implementation and training details.}
The point-voxel encoder operates on a $64^3$ sparse grid with candidate radius $3.5$ voxels, and Open CASCADE instantiates and composes the recovered elements. Training runs sequentially across support recovery, profile-field decoding, region/execution decoding, and smooth 2D deformation using AdamW with linear warmup, cosine decay, and peak learning rate up to $3\times10^{-4}$ on a single NVIDIA RTX 3090 GPU.

\subsection{Executable CAD Reconstruction}

We first evaluate the geometry of executed CAD solids, providing a common basis for comparing reconstruction methods with different intermediate representations.

\paragraph{Comparison protocol.}
We compare our approach against representative methods, including Point2Cyl \citep{uy2022point2cyl}, ExtrudeNet \citep{ren2022extrudenet}, SECAD-Net \citep{li2023secad}, DeepCAD \citep{wu2021deepcad}, TransCAD \citep{dupont2024transcad}, CAD-Diffuser \citep{ma2024caddiffuser}, CAD-SIGNet \citep{khan2024cadsignet}, and MiCADangelo \citep{karadeniz2025micadangelo}. For geometry-based baselines, we follow the executable reconstruction settings reported by CAD-Diffuser. CAD-SIGNet$^\ast$ selects the best-matching reconstruction from multiple test-time candidates.

\paragraph{Quantitative comparison.}
We assess surface and edge alignment using median Chamfer distance (CD) and edge Chamfer distance (ECD), normal agreement using normal consistency (NC), and volumetric overlap using solid IoU. Invalid ratio (IR) is the percentage of requested reconstructions that fail CAD execution.

As shown in Table~\ref{tab:final-cad}, our method achieves the highest solid IoU on both datasets, demonstrating more faithful recovery of the volume defined by the reference CAD geometry. On Fusion 360 Gallery, it also achieves the best reported results across the remaining metrics, combining accurate surfaces and edges with reliable execution. On DeepCAD, our single-pass model achieves the highest solid IoU ($83.2\%$) and normal consistency ($0.902$) with near-best Chamfer distance ($0.21$ vs.\ $0.20$ for MiCADangelo), while maintaining a low invalid ratio ($1.9\%$) without multi-candidate selection.

\begin{figure*}[t]
    \centering
    \includegraphics[width=\textwidth]{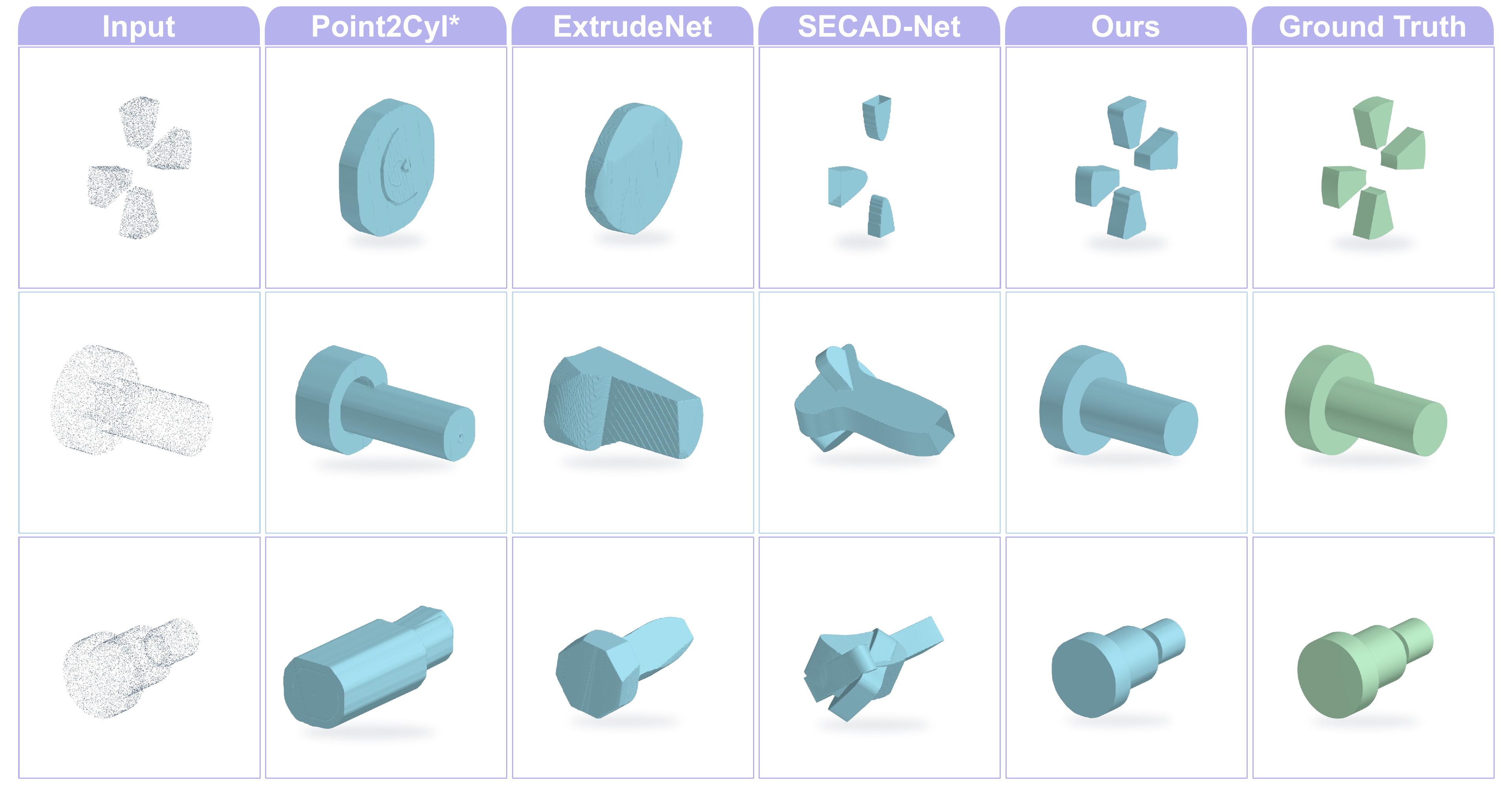}
    \caption{Executed CAD reconstructions under identical camera views. Point2Cyl$^\ast$ uses a separate GT-assisted visualization protocol and does not correspond to the quantitative setting in Table~\ref{tab:final-cad}.}
    \label{fig:qualitative-comparison}
\end{figure*}

\paragraph{Qualitative comparison.}
Figure~\ref{fig:qualitative-comparison} compares representative reconstructions under identical camera views. In the first example, our reconstruction preserves all four spatially separated parts, whereas the baselines either fill the intervening space or omit parts. This example illustrates why complete construction elements cannot be recovered from local boundary connectivity alone.

\subsection{Point Assignment and Element Geometry}

We next examine the recovered elements before Boolean composition, since agreement in the final solid alone does not establish whether sampled boundary points are assigned to the appropriate elements or whether their geometry is estimated accurately. For this evaluation, we use Fusion 360 Gallery element annotations to assess point assignment, frames, and geometric fitting (Table~\ref{tab:extrusion-recovery}).

\begin{table}[t]
\centering
{
\small
\begin{tabular*}{\columnwidth}{@{\extracolsep{\fill}}lccc@{}}
\toprule
\begin{tabular}[c]{@{}l@{}}Metric\end{tabular}
& \begin{tabular}[c]{@{}c@{}}Point2Cyl\\w/o $L_{\mathrm{sketch}}$\end{tabular}
& \begin{tabular}[c]{@{}c@{}}Point2Cyl\end{tabular}
& \begin{tabular}[c]{@{}c@{}}\textbf{Ours}\end{tabular} \\
\midrule
\multicolumn{4}{l}{\textit{Point assignment}} \\
Seg. IoU$\uparrow$   & 0.6990 & \underline{0.7360} & \textbf{0.8454} \\
Normal$\downarrow$   & 8.747  & \underline{8.547}  & \textbf{7.185} \\
Base/barrel$\uparrow$ & \underline{0.9130} & 0.9110 & \textbf{0.9229} \\
\addlinespace
\multicolumn{4}{l}{\textit{Element frame}} \\
Axis$\downarrow$     & 9.795  & \underline{8.137}  & \textbf{6.804} \\
Center$\downarrow$   & 0.0727 & \underline{0.0525} & \textbf{0.0124} \\
\addlinespace
\multicolumn{4}{l}{\textit{Geometric fit}} \\
Fit Cyl$\downarrow$  & 0.0826 & \underline{0.0704} & \textbf{0.0557} \\
Fit Glob$\downarrow$ & 0.0352 & \underline{0.0305} & \textbf{0.0149} \\
\bottomrule
\end{tabular*}
}
\caption{Point assignment and element geometry recovery on Fusion 360 Gallery. Normal and axis errors are measured in degrees; center error uses normalized object coordinates.}
\label{tab:extrusion-recovery}
\end{table}

\paragraph{Point assignment.}
To assess whether sampled boundary points are grouped into the appropriate construction elements, we follow Point2Cyl \citep{uy2022point2cyl} and report the mean segmentation IoU after one-to-one Hungarian matching, denoted as Seg. IoU in the table. We also evaluate surface normal prediction and base/barrel classification as geometric cues for element recovery. As shown in Table~\ref{tab:extrusion-recovery}, our method achieves more accurate point assignment than both Point2Cyl variants, together with improved normal prediction and base/barrel classification. These results indicate that our method better identifies which points belong together and the geometric cues associated with them.

\paragraph{Element geometry.}
We further examine whether the recovered elements accurately reproduce the geometry underlying the recovered supports. Axis error measures orientation, and Center is the squared position error in normalized object coordinates. Fit Cyl measures cross-sectional agreement after element matching, whereas Fit Glob evaluates each barrel point against the best-fitting predicted profile field. Our method achieves lower errors across all these measures, indicating more accurate element frames and closer geometric fits. Directly evaluating the remaining executable parameters on Fusion 360 Gallery further yields $77.94\%$ profile-region IoU, $0.0528$ extent $\ell_1$ error, $79.43\%$ Boolean operation accuracy, and $73.14\%$ pairwise execution-order accuracy. Together with the point assignment results, this shows that the gains extend beyond final solid agreement to both point membership and element geometry.

\subsection{Ablation and Design Analysis}

We examine how graph construction and affinity supervision affect support recovery and subsequent parameter estimation.

\begin{figure}[t]
    \centering
    \includegraphics[width=\columnwidth]{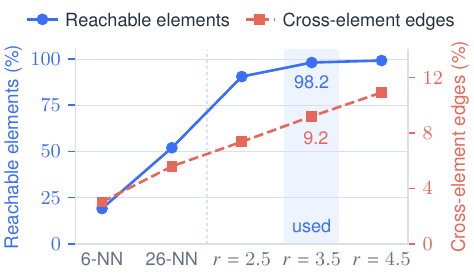}
    \caption{Candidate graph coverage on the calibration split: same-element reachability and cross-element edge ratio.}
    \label{fig:candidate-graph-coverage}
\end{figure}

\paragraph{Candidate graph coverage.}
To make disconnected supports recoverable, we select the candidate radius based on same-element reachability (Figure~\ref{fig:candidate-graph-coverage}). Even 26-neighbor lattice adjacency connects only $52.01\%$ of the annotated elements, whereas a radius of $3.5$ voxels makes $98.15\%$ reachable with $9.20\%$ cross-element candidates on the calibration split ($98.38\%$ on the full test split, saturating at $99.07\%$ for $r=5.0$). Larger radii offer little additional coverage. This choice provides paths for reconnecting sampled points, while predicted affinities determine which links to accept.

\paragraph{Pairwise affinities versus global assignment.}
We compare an $8$-slot global assignment baseline, edge-wise affinities, and structured affinities using the same parameter recovery and CAD execution pipeline, without ground truth at test time (Table~\ref{tab:structured-supervision}). Segmentation IoU measures support overlap; fragmentation count, merge impurity, and count MAE capture split, merge, and element-count errors. Although global assignment achieves the lowest structural errors, affinity-based recovery yields better support overlap and final geometry. Edge-wise affinities still over-split severely, showing that overlap alone does not ensure a coherent partition.

\begin{table}[ht]
\centering
{
\small
\begin{tabular*}{\columnwidth}{@{\extracolsep{\fill}}lccc@{}}
\toprule
\begin{tabular}[c]{@{}l@{}}Metric\end{tabular}
& \begin{tabular}[c]{@{}c@{}}Global\\assignment\end{tabular}
& \begin{tabular}[c]{@{}c@{}}Edge-wise\\affinities\end{tabular}
& \begin{tabular}[c]{@{}c@{}}\textbf{Structured}\\\textbf{affinities}\end{tabular} \\
\midrule
\multicolumn{4}{l}{\textit{Full Fusion 360 Gallery evaluation}} \\
Seg. IoU$\uparrow$
& 0.8038
& \underline{0.8496}
& \textbf{0.8513} \\
Fragmentation count$\downarrow$
& \textbf{1.27}
& 16.35
& \underline{2.67} \\
Count MAE$\downarrow$
& \textbf{0.78}
& 38.65
& \underline{1.28} \\
Merge impurity$\downarrow$
& \textbf{0.0488}
& \underline{0.0552}
& 0.0716 \\
Fit Cyl$\downarrow$
& \underline{0.0839}
& 6.2176
& \textbf{0.0557} \\
Solid IoU$\uparrow$
& 0.6725
& \underline{0.6905}
& \textbf{0.7182} \\
\addlinespace
\multicolumn{4}{l}{\textit{Disconnected-support subset (17.3\% of test split)}} \\
Fragmentation count$\downarrow$
& \textbf{1.80}
& 18.37
& \underline{3.88} \\
Fit Cyl$\downarrow$
& \underline{0.1240}
& 33.7355
& \textbf{0.0917} \\
Solid IoU$\uparrow$
& 0.6542
& \underline{0.6826}
& \textbf{0.7085} \\
\bottomrule
\end{tabular*}
}
\caption{Controlled comparison of point assignment models sharing the parameter recovery and CAD pipeline; partition metrics are evaluated over occupied surface-voxel nodes. The disconnected-support subset uses reference annotations.}
\label{tab:structured-supervision}
\end{table}

\paragraph{Effect of structured supervision and error analysis.}
To isolate its contribution, we compare affinity models differing only in the structured objective (Table~\ref{tab:structured-supervision}). Structured supervision reduces fragmentation count by $83.7\%$ and improves solid IoU by $2.77$ percentage points (pp), alongside substantially lower fitting error. Segmentation IoU changes little, showing that gains stem from support organization beyond average overlap. Although merge impurity increases modestly, added merge errors concentrate near element-contact boundaries ($56.6\%$ within $2$ voxels; median impure-support contamination $3.23\%$), and among shapes with higher impurity, jointly valid models still gain $+2.97$ pp solid IoU ($9$ regain valid execution vs.\ $3$ lost). All $7$ invalid Fusion 360 runs fail at profile extraction ($4$ degenerate, $2$ border-truncated, $1$ invalid loop), with higher IR on holed profiles ($1.13\%$ vs.\ $0.31\%$).

\paragraph{Recovery from disconnected supports and component roles.}
On the disconnected-support subset ($17.3\%$ of test shapes), structured supervision again reduces fragmentation and raises solid IoU by $2.59$ pp over edge-wise affinities. On identical structured affinities, MWS yields lower fragmentation ($2.67$) than full-graph Multicut ($2.85$) and Lifted Multicut ($3.00$) \citep{DBLP:conf/iccv/KeuperLBLBA15}. With frozen weights, bypassing the completion residual reduces solid IoU by $6.29$ pp and raises IR by $13.70$ pp, while all-Add operations reduce solid IoU by $2.38$ pp ($6.06$ pp on mixed-operation models).

\paragraph{Perturbation robustness and real depth scans.}
Table~\ref{tab:robustness} evaluates perturbed Fusion 360 models and real ITODD scans \citep{drost2017itodd}. Our method retains large IoU gains over Point2Cyl under noise, missing points, and outliers, and on real scans ($87.5\%$ lower median CD).

\begin{table}[t]
\centering
{
\small
\begin{tabular*}{\columnwidth}{@{\extracolsep{\fill}}lcc@{}}
\toprule
Condition & Point2Cyl & \textbf{Ours} \\
\midrule
\multicolumn{3}{l}{\textit{Perturbed Fusion 360 Gallery (Solid IoU$\uparrow$, \%)}} \\
Clean & 44.4 & \textbf{72.9} \\
Gaussian noise ($\sigma=0.05h$ / $0.10h$) & 46.1 / 36.9 & \textbf{69.3} / \textbf{62.1} \\
Missing points ($1\%$ / $3\%$) & 43.3 / 45.7 & \textbf{72.3} / \textbf{72.4} \\
Outliers ($1\%$) & 28.6 & \textbf{68.6} \\
\midrule
ITODD real scans (Med.\ CD$\downarrow$, $\times10^3$) & 52.38 & \textbf{6.57} \\
\bottomrule
\end{tabular*}
}
\caption{Robustness on $128$ perturbed Fusion 360 models ($h$: $64^3$ voxel width; Point2Cyl GT-assisted) and real ITODD scans (Point2Cyl all-Add; ours yields executable CAD).}
\label{tab:robustness}
\end{table}

\section{Conclusion}

We present an approach to executable CAD reconstruction that recovers construction elements from final-surface point clouds. Each element binds its boundary support to executable parameters, allowing partial and disconnected points left by Boolean composition to be completed jointly. Affinity prediction with structured supervision further recovers coherent element partitions for parameter estimation and CAD execution. Experiments show improved volumetric agreement, point assignment, and element geometry, supporting construction elements rather than connected surface regions as recovery units for editable CAD. Future work includes extending recovery beyond sketch-extrude operations (e.g., revolve, sweep, loft, and fillets) and developing decomposition-invariant element metrics.

\section*{Acknowledgments}
This work was supported by New Generation Artificial Intelligence-National Science and Technology Major Project under Grant No.\ 2025ZD0124204, the National Natural Science Foundation of China under Grant Nos.\ U24A20252 and 62327808, Fundamental and Interdisciplinary Disciplines Breakthrough Plan of the Ministry of Education of China under Grant No.\ JYB2025XDXM504, and Guangdong Major Project of Basic and Applied Basic Research under Grant No.\ 2023B0303000009.

\bibliography{references}

\clearpage
\appendix
\setcounter{equation}{0}
\setcounter{figure}{0}
\setcounter{table}{0}
\renewcommand{\theequation}{S\arabic{equation}}
\renewcommand{\thefigure}{S\arabic{figure}}
\renewcommand{\thetable}{S\arabic{table}}

\twocolumn[{
\begin{center}
    {\LARGE\bfseries Supplementary Material\par}
    \vspace{0.5em}
    {\large Beyond the Final Surface: Recovering Construction Elements from Point Clouds\par}
\end{center}
\vspace{1.2em}
}]

\section{Scope and Organization}

This supplementary material provides definitions, implementation details, and extended analyses complementing the main paper. It first states what can be observed from the final surface and formalizes construction elements, then details data processing, training, affinity learning, parameter decoding, and CAD execution. A qualitative section visualizes intermediate construction recovery, followed by evaluation protocols, paired test-set uncertainty, structured-objective ablations, candidate-graph calibration, partition-backend and test-set radius studies, error and intervention analyses, and perturbation/real-scan robustness evaluations.

\section{Observable Elements and Equivalent Executions}
\label{sec:supp-observation-boundary}

\paragraph{Final-surface observation.}
Let a sketch-extrude construction contain executable elements
$\mathcal E=(E_1,\ldots,E_M)$ and let
$\mathcal B=\operatorname{Exec}(\mathcal E)$ be the solid returned by the CAD
kernel.  The network observes only a point sample
$\mathcal P=\{\mathbf x_i\}_{i=1}^{N}$ from the final surface
$\partial\mathcal B$.  Boolean composition may remove faces of an earlier
element, retain several disconnected parts of one element, or create contact
between faces associated with different elements.  The mapping
$\mathcal E\mapsto\partial\mathcal B\mapsto\mathcal P$ is therefore
many-to-one and does not expose an authoring history.

For an annotated target element $m$, its observable support is:
\begin{equation}
\mathcal S_m=\{\mathbf x_i\in\mathcal P:c_i=m\},
\label{eq:supp-observable-support}
\end{equation}
where $c_i$ is the reference element label of $\mathbf x_i$ and is used only
as a training target or evaluation reference.  A
source operation with $\mathcal S_m=\varnothing$ leaves no sampled boundary points
for identification from the input and is excluded from element supervision and element counting.  This
restriction concerns observability rather than CAD validity: the executed
solid still reflects every source operation that affected its final geometry.

\paragraph{Annotated decomposition and equivalent executions.}
Element-level supervision follows the benchmark's annotated sketch-extrude
decomposition.  This target provides a reproducible correspondence between
sampled boundary points and executable element parameters, but it need not be the unique program
that realizes the solid.  We call two executable constructions
$\mathcal E$ and $\mathcal E'$ geometrically equivalent when their kernel
outputs agree up to the evaluation tolerance:
\begin{equation}
\mathcal E\sim_{\mathrm{geom}}\mathcal E'
\quad\Longleftrightarrow\quad
\operatorname{Vol}\!\left(
\operatorname{Exec}(\mathcal E)\mathbin{\triangle}
\operatorname{Exec}(\mathcal E')\right)\leq\varepsilon_{\mathrm{geom}},
\label{eq:supp-construction-equivalence}
\end{equation}
where $\operatorname{Vol}$ denotes solid volume, $\triangle$ denotes symmetric
difference, and $\varepsilon_{\mathrm{geom}}$ is the tolerance of the geometry
evaluator.
Element metrics evaluate agreement with the annotated decomposition, whereas
final-geometry metrics can credit a different executable decomposition that
produces the same solid.

\paragraph{Execution order.}
The predicted order is similarly an execution constraint, not a historical
claim.  An order is compatible when the predicted profiles, extents, and Boolean
operations execute to the intended solid.  Order annotations derived from the
source program supervise unambiguous Fusion elements; elements in the same
group may tie, and ambiguous or unmatched targets are masked.

\section{Datasets and Preprocessing}
\label{sec:supp-datasets}

\paragraph{Dataset roles.}
We evaluate on Fusion 360 Gallery and DeepCAD
\citep{DBLP:journals/tog/WillisPLCDLSM21,uy2022point2cyl,wu2021deepcad}.
Fusion supplies dense point-level element annotations used for point assignment,
frame evaluation, and evaluation of affinity supervision.  Both datasets provide executable
CAD programs for evaluating final geometry.  Every network
input contains $8{,}192$ normalized XYZ samples.  Normals, element labels,
base/barrel labels, frame parameters, profiles, Boolean operations, and execution
orders are targets or references only and are not inference inputs.

\paragraph{Fusion 360 Gallery.}
We use the processed split distributed for extrusion recovery by Point2Cyl
\citep{uy2022point2cyl}.  Each record contains sampled surface points and
normals, element assignments, base/barrel labels, extrusion axes and centers,
forward and backward extents, operation labels, and sampled profiles.  A deterministic
alignment with the source program provides order targets for exact matches;
ambiguous and unmatched positions remain eligible for support and geometry
evaluation but are masked for order supervision.  We retain the released
coordinates, split, and construction labels.

\paragraph{DeepCAD.}
Open CASCADE executes each source program while retaining the association
between surviving faces and construction elements \citep{wu2021deepcad}.  We
sample surface points in proportion to triangle area, center the point set, and
divide all coordinates by its maximum radius.  Centers and extents use the
same transform, and axes are unit normalized.  Profile references are obtained
by projecting barrel points into the local element frame and applying the
normalization defined under Profile Coordinates and Completion.  Sampling is
deterministic per model and data stream.

\section{Implementation and Training Details}
\label{sec:supp-implementation}

\paragraph{Architecture.}
The point-voxel encoder consumes $8{,}192$ XYZ samples on a $64^3$ sparse
grid.  Four stages have channel widths $(32,64,128,256)$ and two residual
blocks per stage, followed by a global bottleneck and a skip decoder.  The
affinity network has hidden width $256$, four message-passing blocks,
and an exact lattice radius of $3.5$ voxels.  The element encoder
combines recovered node features, normalized coordinates, predicted normals,
axes, and uncertainty.  Profile recovery aggregates support points over eight axial
slices.  The execution head processes all recovered element tokens from the
same shape before predicting Boolean operations and order scores.

\paragraph{Training schedule.}
Training is staged so that each module is optimized against the representation
it consumes at inference, using a deterministic $3{,}137/784$
element-count-stratified train/validation split of the Fusion~360 training set
($3{,}921$ shapes).  First, the Stage~1 point-voxel encoder and structured
affinity network are trained jointly from scratch for $40$ epochs (warmup $3$
epochs) with batch size $4$, four-step gradient accumulation, peak learning
rate $3\times10^{-4}$, weight decay $10^{-2}$, and mixed precision; the best
validation checkpoint exports fixed Mutex Watershed predicted supports for
Stage~2.  Next, the Stage~2 element encoder, frame decoder, and continuous 2D
profile field carrier (with an independent sparse point-voxel backbone) are
trained from scratch for $24$ epochs (warmup $2$ epochs) in FP32 with
budget-bounded batches (up to $4$ shapes, $20{,}000$ nodes, and $16$ profile
components), four-step accumulation, learning rate $2\times10^{-4}$ ($10^{-4}$
for the backbone), and weight decay $2\times10^{-2}$.  With the carrier frozen,
the closed profile-region decoder and Boolean operation/execution-order head
are trained jointly for $12$ epochs (warmup $1$ epoch) in FP32 at learning rate
$10^{-4}$ (weight decay $2\times10^{-2}$, four-step accumulation).  Finally,
with all preceding modules frozen, the smooth 2D diffeomorphic deformation
field is trained for $6$ epochs (warmup $1$ epoch) with mixed precision,
budget-bounded batches (up to $2$ shapes), eight-step accumulation, peak
learning rate $3\times10^{-4}$, and weight decay $2\times10^{-2}$.

All stages use AdamW with $(\beta_1,\beta_2)=(0.9,0.999)$, linear warmup
followed by cosine decay to $10^{-6}$, and gradient clipping at $1.0$.  Hard
partition assignments remain fixed during Stage~2 element encoding and
parameter recovery, and numerically sensitive geometric operations are
evaluated in FP32.

\paragraph{Development choices.}
Model and graph settings are chosen on the training and validation splits.
Table~\ref{tab:supp-development-choices} lists the choices that materially
affect construction recovery.

\begin{table*}[t]
\centering
\small
\setlength{\tabcolsep}{4.0pt}
\begin{tabular}{@{}p{0.19\textwidth}p{0.31\textwidth}p{0.18\textwidth}p{0.25\textwidth}@{}}
\toprule
Choice & Values compared & Selected & Selection criterion \\
\midrule
Candidate graph & 6-, 18-, 26-neighbor; radius 2.5, 3.5, 4.5 & radius 3.5 & reachability, cross-element edge fraction, graph size \\
Structured terms & edge-wise; three leave-one-out variants; all terms & all terms & matched support, fragmentation count, count, merge \\
Profile input & direct decoder; capacity-matched 2D completion; eight slices & eight slices & profile fit, precision, coverage \\
Base learning rate & $10^{-4}$, $2\times10^{-4}$, $3\times10^{-4}$ & $3\times10^{-4}$ (S1/def.); $2\times10^{-4}$/$10^{-4}$ (S2) & validation objective and geometry metrics \\
\bottomrule
\end{tabular}
\caption{Principal development comparisons.  Selection uses training-side or validation evidence rather than formal test results.}
\label{tab:supp-development-choices}
\end{table*}

\paragraph{Run count and randomness.}
Each trainable condition is obtained from one formal training run unless
stated otherwise.  Python, NumPy, PyTorch, CUDA devices, distributed ranks,
data-loader workers, and deterministic evaluation samplers receive recorded
seeds, while training permits optimized nondeterministic CUDA kernels.
Table~\ref{tab:supp-paired-uncertainty} reports paired bootstrap intervals
over the test set for the Edge-wise versus Structured comparison.

\paragraph{Computing environment.}
Each training stage uses one NVIDIA GeForce RTX 3090 GPU with 24\,GiB memory
on a host with two Intel Xeon Gold 6148 CPUs, 235\,GiB system memory, and
Ubuntu 24.04.4 LTS.  The software stack uses Python 3.11.15, PyTorch 2.5.0
with CUDA 12.1, cuDNN 9.1, NumPy 2.4.4, SciPy 1.17.1, spconv 2.3.8,
scikit-image 0.26.0, scikit-learn 1.9.0, and Open CASCADE 7.9.0.

\section{Notation and Conventions}
\label{sec:supp-notation}

Unhatted quantities denote sampled points, reference annotations, or fixed constructions
unless stated otherwise.  Scalars are italic, vector-valued quantities are
bold, and multi-letter functions and metrics are upright.  The normalized
profile $\widetilde\Gamma_m$ is an internal decoder representation, whereas
$\widehat\Gamma_m$ is the physical cross section supplied to the CAD kernel.

\begin{table*}[t]
\centering
\small
\setlength{\tabcolsep}{4pt}
\begin{tabular}{@{}p{0.18\textwidth}p{0.48\textwidth}p{0.27\textwidth}@{}}
\toprule
Symbol & Meaning & Convention \\
\midrule
$\mathcal P=\{\mathbf x_i\}_{i=1}^{N}$ & points sampled from the final surface & calligraphic uppercase for sets; bold lowercase for vectors \\
$\widehat{\mathcal E}$, $\widehat M$ & recovered element set and its size & hats denote predictions \\
$\widehat E_m=(\widehat{\mathcal S}_m,\widehat\Theta_m)$ & one construction element comprising a support and parameter tuple & element-level recovery target \\
$\widehat{\mathcal C}_k$, $\widehat{\mathcal S}_k$ & graph component and its point support & components contain graph nodes; supports contain sampled points \\
$\mathcal R_{ma}$, $\mathcal T_m$ & connected component $a$ of the annotated support of reference element $m$, and lifted scaffold edges & $\mathcal R$ is reserved for reference support components \\
$\widehat{\mathcal F}_m$ & frame $(\widehat{\mathbf c}_m,[\widehat{\mathbf u}_m,\widehat{\mathbf v}_m,\widehat{\mathbf a}_m])$ & $\widehat{\mathbf a}_m$ is unoriented \\
$\widehat h_m^-,\widehat h_m^+$ & backward and forward distances along $-\widehat{\mathbf a}_m$ and $+\widehat{\mathbf a}_m$ & nonnegative scalars \\
$\widetilde\Gamma_m,\widehat\Gamma_m,\rho_m$ & normalized profile, physical profile, and scale & $\rho_m$ is internal; $\widehat\Gamma_m$ is executable \\
$\widehat o_m,\widehat r_m$ & Boolean operation and order score & sorting $\widehat r_m$ gives an execution position \\
$\mathcal G_{\pm}=(\mathcal V,\mathcal A_r)$, $e=\{u,v\}$ & candidate affinity graph and one undirected candidate edge & distinct node pairs only \\
$\mathcal A_{\mathrm{local}}\subseteq\mathcal A_r$ & locally adjacent candidate edges & support the local affinity prior \\
$c_i,c_u$ & reference element labels of point $i$ and graph node $u$ & used only for supervision and evaluation \\
$y_e,\ell_e$ & binary affinity target and per-edge affinity loss & $y_e=1$ for the same element and $0$ otherwise \\
$s_e,p_e,\Delta_e$ & final affinity logit, local prior, and residual & $p_e=0$ outside $\mathcal A_{\mathrm{local}}$ \\
$\gamma_e,u_e,g_e$ & raw gate logit, endpoint uncertainty, and correction gate & $g_e=\sigma(\gamma_e-u_e)$ \\
$\mathcal L$, $\mu$, $\lambda$ & loss, margin, and loss weight & scalar objective quantities \\
$\mathcal B,\widehat{\mathcal B}$ & target and predicted CAD solids & not used for edge sets \\
\bottomrule
\end{tabular}
\caption{Mathematical notation used in the main paper and this document.}
\label{tab:supp-notation}
\end{table*}

\section{Element Support Recovery}
\label{sec:supp-support-recovery}

\subsection{Affinity Objective}

For a valid edge $e$, let
$\ell_e=\operatorname{BCEWithLogits}(s_e,y_e)$ be its affinity loss, let $\mathcal A_b$ be the
candidates in sample $b$, and let
$\mathcal A_b^-=\{e\in\mathcal A_b:y_e=0\}$.  Define active sample sets
$\mathcal I_{\mathrm{nat}}=\{b:|\mathcal A_b|>0\}$ and
$\mathcal I_{\mathrm{bnd}}=\{b:|\mathcal A_b^-|>0\}$.  Affinity and boundary
terms are balanced within each sample before averaging across active samples:
\begin{equation}
\begin{aligned}
\mathcal L_{\mathrm{nat}}
&=\frac{1}{|\mathcal I_{\mathrm{nat}}|}
\sum_{b\in\mathcal I_{\mathrm{nat}}}\frac{1}{|\mathcal A_b|}
\sum_{e\in\mathcal A_b}\ell_e,\\
\mathcal L_{\mathrm{bnd}}
&=\frac{1}{|\mathcal I_{\mathrm{bnd}}|}
\sum_{b\in\mathcal I_{\mathrm{bnd}}}\frac{1}{|\mathcal A_b^-|}
\sum_{e\in\mathcal A_b^-}\ell_e .
\end{aligned}
\label{eq:supp-affinity-bce}
\end{equation}
An objective term is zero when its active index set is empty.

Let $\mathcal A=\bigcup_b\mathcal A_b$ and let
$\mathcal A_{\mathrm{local}}\subseteq\mathcal A$ be the locally adjacent
candidates.  For confidence margin $\delta_p=1$, the eligible local-prior set
and its consistency objective are:
\begin{equation}
\begin{aligned}
\mathcal A_{\mathrm{prior}}
&=\{e\in\mathcal A_{\mathrm{local}}:|p_e|\ge\delta_p,\,
(2y_e-1)p_e>0\},\\
\mathcal L_{\mathrm{prior}}
&=\frac{1}{|\mathcal A_{\mathrm{prior}}|}
\sum_{e\in\mathcal A_{\mathrm{prior}}}(s_e-p_e)^2 .
\end{aligned}
\label{eq:supp-local-prior}
\end{equation}
Node normal and axis losses use the sign-invariant cosine error
$1-|\widehat{\mathbf d}^{\top}\mathbf d|$ for
$\mathbf d\in\{\mathbf n,\mathbf a\}$.  For edge $e=\{u,v\}$,
$\eta_u$ and $\eta_v$ denote the predicted log uncertainties of its endpoint
nodes.  With
$u_e=\tfrac12[\operatorname{softplus}(\eta_u)+
\operatorname{softplus}(\eta_v)]$, the uncertainty objective is:
\begin{equation}
\mathcal L_{\mathrm{unc}}
=\frac{1}{|\mathcal A|}\sum_{e\in\mathcal A}
\left[\exp(-u_e)\operatorname{stopgrad}(\ell_e)+u_e\right],
\label{eq:supp-affinity-uncertainty}
\end{equation}
where $\operatorname{stopgrad}$ blocks gradients through the edge error while
preserving its forward value.  Let $\gamma_e$ be the learned gate logit obtained
from the edge representation.  With $\sigma$ denoting the logistic sigmoid,
the correction gate used in the affinity logit is
$g_e=\sigma(\gamma_e-u_e)$.  This learned edge uncertainty summarizes endpoint reliability and attenuates
affinity corrections over ambiguous local geometry.

\subsection{Structured Partition Terms}

Let $\mathcal R_m=\{\mathcal R_{m1},\ldots,\mathcal R_{mK_m}\}$ be the
6-neighbor connected components of the annotated support of reference element
$m$.  We construct $\mathcal H_m$ over these components, with $\{a,b\}$ present exactly when a radius candidate joins
$\mathcal R_{ma}$ and $\mathcal R_{mb}$.  For each such pair, the shortest
candidate is lifted from the minimum spanning forest over $\mathcal H_m$:
\begin{equation}
\begin{aligned}
e_{ab}^{*}
&=\arg\min_{\substack{\{u,v\}\in\mathcal A_r\\
u\in\mathcal R_{ma},\,v\in\mathcal R_{mb}}}
\|\mathbf z_u-\mathbf z_v\|_2^2,\\
\mathcal T_m
&=\{e_{ab}^{*}:\{a,b\}\in
\operatorname{MSF}(\mathcal H_m)\}\subseteq\mathcal A_r .
\end{aligned}
\label{eq:supp-scaffold}
\end{equation}
The forest reconnects every pair of support components reachable in the candidate graph
without treating redundant links between components as equally critical.

For reference node labels $c_u$, we define the within- and between-element affinity-logit sets:
\begin{equation}
\begin{aligned}
\mathcal W_m
&=\{s_e:e=\{u,v\}\in\mathcal A,\ c_u=c_v=m\},\\
\mathcal D_{mn}
&=\{s_e:e=\{u,v\}\in\mathcal A,\
\{c_u,c_v\}=\{m,n\}\}.
\end{aligned}
\label{eq:supp-affinity-logit-sets}
\end{equation}
For a finite score set $S$ and temperature $\tau>0$, we define its smooth
extrema using normalized log-mean-exp operators:
\begin{equation}
\begin{aligned}
\operatorname{smax}_{\tau}(S)
&=\tau\log\!\left(\frac{1}{|S|}
\sum_{s\in S}\exp(s/\tau)\right),\\
\operatorname{smin}_{\tau}(S)
&=-\tau\log\!\left(\frac{1}{|S|}
\sum_{s\in S}\exp(-s/\tau)\right).
\end{aligned}
\label{eq:supp-smooth-extrema}
\end{equation}
Normalization prevents the candidate-set size from shifting the approximation.
Scaffold, within-element, and between-element terms are evaluated only for
nonempty $\mathcal T_m$, $\mathcal W_m$, and $\mathcal D_{mn}$.

Let $\mathcal M_S=\{m:|\mathcal T_m|>0\}$ index elements with scaffold
edges, let $\mathcal M_A=\{m:|\mathcal W_m|>0\}$ index elements with valid
internal edges, and let
$\mathcal I_B=\{\{m,n\}:m<n,\ |\mathcal D_{mn}|>0\}$ index unordered element
pairs with between-element edges.  With $\phi=\operatorname{softplus}$, the
structured objective in the main paper expands to:
\begin{equation}
\begin{aligned}
\mathcal{L}_{\mathrm{struct}}
&=\frac{\lambda_S}{|\mathcal{M}_S|}\sum_{m\in\mathcal{M}_S}
  \frac{\sum_{e\in\mathcal{T}_m}\phi(\mu_S-s_e)}{|\mathcal{T}_m|}\\
&\quad+\frac{\lambda_A}{|\mathcal{M}_A|}\sum_{m\in\mathcal{M}_A}
  \phi\!\left(\mu_A-\operatorname{smin}_{\tau}(\mathcal{W}_m)\right)\\
&\quad+\frac{\lambda_B}{|\mathcal{I}_B|}\sum_{\{m,n\}\in\mathcal{I}_B}
  \phi\!\left(\mu_B+\operatorname{smax}_{\tau}(\mathcal{D}_{mn})\right).
\end{aligned}
\label{eq:supp-structured-objective}
\end{equation}
Each of the three terms is set to zero when its corresponding outer active set
is empty.

With $\mathcal L_{\mathrm{struct}}$ from the main paper, the complete
affinity objective is:
\begin{equation}
\begin{aligned}
\mathcal L_{\mathrm{aff}}
={}&\mathcal L_{\mathrm{nat}}+0.5\mathcal L_{\mathrm{bnd}}
+0.1\mathcal L_{\mathrm{prior}}
+0.2\mathcal L_{\mathrm{normal}}\\
&+0.2\mathcal L_{\mathrm{axis}}
+0.05\mathcal L_{\mathrm{unc}}
+\mathcal L_{\mathrm{struct}}.
\end{aligned}
\label{eq:supp-complete-affinity}
\end{equation}
The structured term uses $\tau=0.25$, margins
$(\mu_S,\mu_A,\mu_B)=(1,1,1)$, and weights
$(\lambda_S,\lambda_A,\lambda_B)=(0.5,0.5,0.25)$.

\subsection{Mutex Watershed Partition}

At inference, Mutex Watershed receives the affinity logits and processes
candidates in descending confidence magnitude.  A positive edge proposes a
component union; the union is accepted only if no active mutex constraint
separates the two components.  A negative edge records such a constraint
between the current components.  The resulting partition is:
\begin{equation}
\widehat{\mathcal C}
=\operatorname{MWS}(\mathcal G_{\pm},\{s_e\})
=\{\widehat{\mathcal C}_k\}_{k=1}^{\widehat M},
\label{eq:supp-hard-partition}
\end{equation}
where each graph component induces the point support
$\widehat{\mathcal S}_k$.  The operation requires neither seed components nor
a prescribed output count.  It is discrete: affinity objectives train the
edge logits, while gradients from downstream parameter recovery do not pass
through the partition.

\section{Element Parameters and CAD Execution}
\label{sec:supp-cad-realization}

\subsection{Element Encoding and Frame Convention}

For each recovered support, the element encoder applies local
attention to node features and coordinates, then exchanges token-level context
between components from the same object.  Geometry cues include predicted
normals, unoriented axes, support quality, and uncertainty.  A frame
decoder predicts each element's unoriented axis, center, and forward and
backward extents via bounded tangent-space refinement from geometric frame estimates.

To state the canonical frame convention, write the selected predicted axis as
$\mathbf a$.  We normalize it and flip its sign if its largest-magnitude
coordinate is negative.  If $\mathbf e_j$ is the global coordinate direction
with the smallest
$|\mathbf a^\top\mathbf e_j|$, the in-plane basis is:
\begin{equation}
\mathbf u=\operatorname{norm}(\mathbf a\times\mathbf e_j),
\qquad
\mathbf v=\operatorname{norm}(\mathbf a\times\mathbf u),
\label{eq:supp-frame-basis}
\end{equation}
where $\operatorname{norm}(\mathbf x)=\mathbf x/\|\mathbf x\|_2$.  This
construction gives $\mathbf u\times\mathbf v=\mathbf a$.  Flipping the
representative axis also exchanges negative- and positive-direction extent
distances.

\subsection{Profile Coordinates and Completion}

For a selected predicted frame, the radial normalization is:
\begin{equation}
\rho_k=\max\!\left(
10^{-4},\frac{1}{0.95}
\max_{\mathbf x_i\in\widehat{\mathcal S}_k}
\left\|
\begin{bmatrix}
\widehat{\mathbf u}_k^\top\\
\widehat{\mathbf v}_k^\top
\end{bmatrix}
(\mathbf x_i-\widehat{\mathbf c}_k)
\right\|_\infty\right).
\label{eq:supp-radial-scale}
\end{equation}
The floor $10^{-4}$ prevents degenerate normalization, while division by
$0.95$ leaves a five-percent margin inside the normalized $[-1,1]^2$ domain.
Removing the axial coordinate sends support points from different extrusion
depths to one normalized sketch plane.  The eight-slice module predicts an
unsigned-distance field, boundary logits, a 2D normal field, and inside logits.
During completion training, two axial slices are
masked.  Its objective combines held-out distance, full-profile coverage,
normal-offset consistency, Eikonal regularization, projected-normal agreement,
and boundary consistency with weights
$1$, $0.5$, $0.25$, $0.1$, $0.25$, and $0.1$.

If marching squares extracts normalized loops
$\widetilde\Gamma_k$, their physical realization is:
\begin{equation}
\widehat\Gamma_k=
\left\{\widehat{\mathbf c}_k+\rho_k
\left(q_1\widehat{\mathbf u}_k+q_2\widehat{\mathbf v}_k\right):
\begin{bmatrix}q_1\\q_2\end{bmatrix}
\in\widetilde\Gamma_k\right\}.
\label{eq:supp-physical-profile}
\end{equation}
The mapping applies to every outer and hole loop.  The extrusion spans the
planes through
$\widehat{\mathbf c}_k-\widehat h_k^-\widehat{\mathbf a}_k$ and
$\widehat{\mathbf c}_k+\widehat h_k^+\widehat{\mathbf a}_k$.

Profile supervision applies binary cross entropy and Dice loss to
the inside field, followed by boundary, offset, and normal constraints on its
level set.  The final stage integrates a smooth 2D velocity field to deform the
profile.  Its regularizer is:
\begin{equation}
\mathcal L_{\mathrm{def}}
=0.10\mathcal L_{\mathrm{smooth}}
+0.05\mathcal L_{\mathrm{bend}}
+\mathcal L_{\mathrm{fold}}
+0.005\mathcal L_{\mathrm{mag}},
\label{eq:supp-profile-deformation}
\end{equation}
where $\mathcal L_{\mathrm{smooth}}$ penalizes first-order spatial variation
of the velocity field, $\mathcal L_{\mathrm{bend}}$ penalizes its second-order
and mixed variation, $\mathcal L_{\mathrm{fold}}$ penalizes Jacobian
determinants below $0.20$, and $\mathcal L_{\mathrm{mag}}$ penalizes squared
displacement magnitude.

\subsection{Boolean Operation, Execution Order, and CAD Execution}

The execution head fuses an element token and a pooled profile token with the
sign-invariant axis matrix $\widehat{\mathbf a}\widehat{\mathbf a}^{\top}$,
center, log-transformed extents, pooled support confidence, and predicted
uncertainty.  Self-attention is restricted to elements from the same input.
Boolean operations use class-weighted cross entropy over Add, Cut, and Intersect
with weights $(1,4,1)$.  Predicted components matched to the same reference
element are balanced so that over-splitting does not increase that element's contribution.

Let $\widehat r_i$ be the predicted order score and $r_i$ an unambiguous target
derived from the source program.  The loss for ordered pairs is:
\begin{equation}
\mathcal L_{\mathrm{ord}}^{ij}
=\operatorname{softplus}\!\left(
1-\operatorname{sign}(r_j-r_i)
(\widehat r_j-\widehat r_i)\right),
\label{eq:supp-order-pair}
\end{equation}
and tied pairs use
$0.25\,\operatorname{smoothL1}(\widehat r_j-\widehat r_i,0)$.
Ordered and tied losses are balanced within each shape before averaging across
the batch.  Missing, unmatched, or ambiguous targets are masked.  At inference,
sorting the scores gives a zero-based contiguous order; exact ties are resolved
by component identifier only to make execution deterministic.

At inference, recovered MWS components are filtered to the core supports covering
$99.5\%$ of occupied support voxels (up to $16$ components per shape).  The
$128{\times}128$ inside-probability field is thresholded at $0.5$, and marching
squares extracts closed contours with deterministic high-connectivity saddle
resolution.  Border-truncated, open, or entirely degenerate contours are rejected,
while isolated sub-pixel degenerate specks are discarded when valid contours are
present.  Containment separates outer loops from holes before
Open CASCADE constructs the sketch face, sweeps it between the extent planes,
and applies the predicted Boolean operation in the recovered order.  The first executable
element must add material.  Kernel output is validated after every operation;
failures contribute to invalid ratio and are not repaired post hoc.

\section{Intermediate Construction Recovery}
\label{sec:supp-intermediate-recovery}

\begin{figure*}[tp]
\centering
\includegraphics[width=\textwidth]{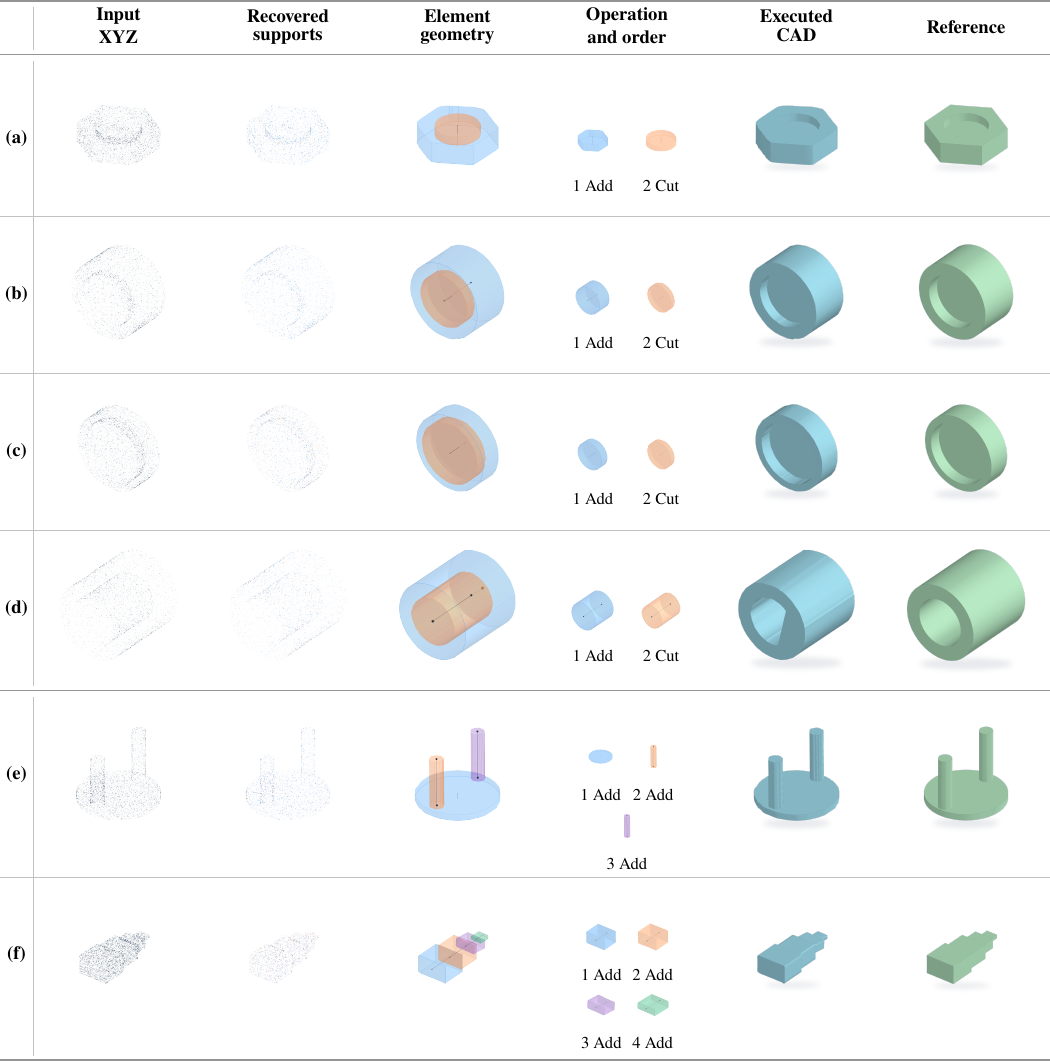}
\caption{Intermediate construction recovery on Fusion 360 Gallery.  Columns
show input XYZ, predicted supports, recovered elements with predicted
axes and forward and backward extents, executable elements ordered and labeled by
Boolean operation, Open CASCADE execution, and the reference solid.  All
intermediate quantities are predicted from XYZ; colors identify construction
elements within each row.  Rows (a)--(f) are samples 000192, 001054, 000049,
000235, 000938, and 000758, respectively.}
\label{fig:supp-intermediate-recovery}
\end{figure*}

Figure~\ref{fig:supp-intermediate-recovery} follows six Fusion examples through
the complete recovery chain.  Starting only from XYZ, the method groups
surviving boundary points, recovers the parameters of each element, predicts its
Boolean operation and execution order, and executes the resulting elements with Open
CASCADE.  Rows (a)--(d) are Add--Cut constructions from the
disconnected-support subset; rows (e)--(f) show that the same representation
binds three and four additive elements into executable constructions.

\section{Evaluation Protocol}
\label{sec:supp-evaluation}

\subsection{Final Geometry}

Prediction and target remain in one physical coordinate frame.  Both are
centered by the target bounding-box center and scaled by its diagonal.  For
equal-size point sets
$\mathcal X=\{\mathbf x_i\}_{i=1}^{K}$ and
$\mathcal Y=\{\mathbf y_j\}_{j=1}^{K}$, we define:
\begin{equation}
\begin{aligned}
\mathrm{CD}_{K}(\mathcal X,\mathcal Y)
&=\frac{1}{K}\sum_i\min_j\|\mathbf x_i-\mathbf y_j\|_2^2\\
&\quad+\frac{1}{K}\sum_j\min_i\|\mathbf y_j-\mathbf x_i\|_2^2 .
\end{aligned}
\label{eq:supp-cd}
\end{equation}
Surface CD uses $K=8{,}192$ area-weighted samples, and the main table reports
the dataset median scaled by $10^3$.

For ECD, we extract geometric feature edges from the predicted and reference
solids, sample $4{,}096$ edge points in proportion to edge length, and apply
Equation~\eqref{eq:supp-cd}; the dataset median is displayed at $\times10^2$.
Let $j(i)$ and $i(j)$ be nearest-neighbor maps in the two Chamfer directions.
Normal consistency is:
\begin{equation}
\mathrm{NC}=\frac{1}{2K}\left(
\sum_i|\mathbf n_i^\top\widehat{\mathbf n}_{j(i)}|
+\sum_j|\widehat{\mathbf n}_j^\top\mathbf n_{i(j)}|
\right),
\label{eq:supp-nc}
\end{equation}
where $\mathbf n_i$ and $\widehat{\mathbf n}_j$ are the unit target and
predicted normals associated with the sampled points.  The absolute dot
product makes NC invariant to a global normal-orientation
flip.

For target and predicted solids $\mathcal B$ and $\widehat{\mathcal B}$, the solid metrics are:
\begin{equation}
\mathrm{IoU}
=\frac{\operatorname{Vol}(\mathcal B\cap\widehat{\mathcal B})}
{\operatorname{Vol}(\mathcal B\cup\widehat{\mathcal B})},
\qquad
\mathrm{IR}=1-\frac{N_{\mathrm{valid}}}{N_{\mathrm{requested}}},
\label{eq:supp-solid-metrics}
\end{equation}
where $\operatorname{Vol}$ denotes solid volume, and $N_{\mathrm{valid}}$ and
$N_{\mathrm{requested}}$ are the numbers of valid and requested executions.
CD, ECD, NC, and IoU are aggregated over valid executions; IR retains every
requested prediction in its denominator.

\subsection{Point Assignment and Element Geometry}

Seg. IoU is point-assignment IoU over the $8{,}192$ sampled input points after maximum-weight one-to-one matching between
predicted and reference elements, averaged over the fixed number of references
so that an unmatched reference contributes zero.  Normal is the mean pointwise
unsigned angular error
$\arccos(|\widehat{\mathbf n}^{\top}\mathbf n|)$ in degrees, and base/barrel is
pointwise classification accuracy.  Axis is the corresponding unsigned angular
error between matched element axes; Center is squared Euclidean error in
normalized object coordinates.

Fit Cyl projects the barrel points of each reference element into its
matched predicted frame and averages the absolute implicit-profile field,
normalized by the reference element count.  Fit Glob evaluates every barrel
point against all predicted unbounded profile fields and averages the smallest
absolute value.  These fitting metrics assess cross-sectional agreement before
bounded element construction and Boolean execution.

\subsection{Partition Measures}

Let $\{\mathcal C_i\}_{i=1}^{M}$ and
$\{\widehat{\mathcal C}_j\}_{j=1}^{\widehat M}$ partition the occupied surface-voxel graph nodes $\mathcal V$ of an input model.
Define
$O_{ij}=|\mathcal C_i\cap\widehat{\mathcal C}_j|$,
$U_{ij}=|\mathcal C_i|+|\widehat{\mathcal C}_j|-O_{ij}$, and
$n=\sum_{ij}O_{ij}$.  Let $\mathfrak M$ be the set of one-to-one partial
matchings and $(x)_+=\max(x,0)$.  The reported measures are:
\begin{align}
\mathrm{SegIoU}
&=\frac{1}{M}\max_{\pi\in\mathfrak M}
\sum_{(i,j)\in\pi}\frac{O_{ij}}{U_{ij}},
\label{eq:supp-seg-iou}\\
\mathrm{FragCount}
&=\frac{1}{M}\sum_i
\bigl(|\{j:O_{ij}>0\}|-1\bigr)_+,
\label{eq:supp-fragmentation}\\
\mathrm{MergeImpurity}
&=1-\frac{1}{n}\sum_j\max_i O_{ij},
\label{eq:supp-merge}\\
\mathrm{CountMAE}
&=|\widehat M-M|.
\label{eq:supp-count}
\end{align}
These quantities are computed per input and averaged over the evaluation set;
CountMAE is therefore the mean of the displayed absolute count error.
An unmatched reference contributes zero to Seg. IoU.  Fragmentation count measures
the additional predicted components intersecting a reference element, whereas
merge impurity measures occupied surface-voxel nodes not belonging to the dominant reference
inside each predicted component.  These complementary measures prevent a
single overlap score from hiding over-splitting or cross-element merging.

\section{Comparison and Controlled Subset Settings}
\label{sec:supp-comparison-settings}

\begin{figure*}[tp]
\centering
\includegraphics[width=\textwidth]{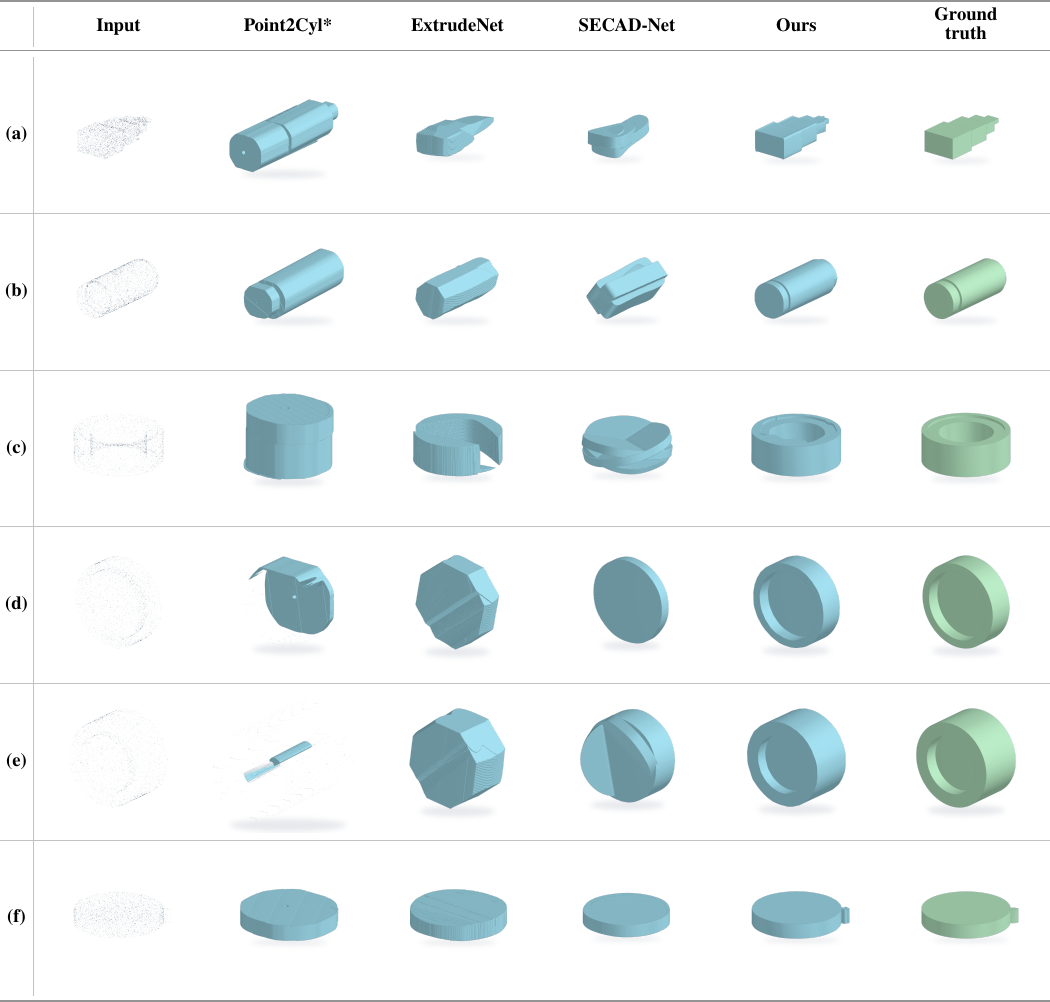}
\caption{Additional executed CAD comparisons on Fusion 360 Gallery under identical cameras and rendering.  Point2Cyl* follows the GT-assisted visualization protocol described above; ExtrudeNet, SECAD-Net, and ours are fully predicted.}
\label{fig:supp-additional-qualitative}
\end{figure*}

\paragraph{Final CAD baselines.}
Table~1 in the main paper compares methods at the shared endpoint of executed CAD
geometry.  For geometry-based baselines, we follow the executable
reconstruction settings reported by CAD-Diffuser
\citep{ma2024caddiffuser}.  Point2Cyl sketches are assembled using the procedure
reported for SECAD-Net; ExtrudeNet retains contributing
sketch-extrusion pairs and converts B\'ezier curves to lines and arcs; and
SECAD-Net uses its released reconstruction pipeline.  CAD-SIGNet follows its
authors' test-time evaluation by generating multiple candidates and reporting
the candidate that best matches the input point cloud
\citep{khan2024cadsignet,karadeniz2025micadangelo}.  The Point2Cyl result in
the qualitative comparison in the main paper is separate and GT-assisted: reference
element labels and count are combined with specified Boolean operations and
order.  It is not the Point2Cyl setting reported in Table~1.
Figure~\ref{fig:supp-additional-qualitative} provides six additional samples
under this comparison setting.

\paragraph{Global assignment control.}
The main ablation compares affinity-based supports with a global assignment
control.  The control assigns all sampled points directly to a fixed set of
globally conditioned element hypotheses and retains the active supports.  It
does not consume candidate affinity logits or apply MWS.
Its supports are passed to the same element encoder, parameter
decoders, execution head, and CAD kernel used by the affinity conditions.
This isolates the effect of global assignment under an identical downstream pipeline.

\paragraph{Disconnected-support subset.}
The disconnected-support subset in Table~3 is defined solely from reference element annotations.
It contains constructions with mixed Boolean operations for which the mean
number of 6-neighbor connected components across annotated supports is greater than one.
Because every evaluated element has nonempty support, this predicate implies
that at least one reference element survives as multiple disconnected surface
regions.  The subset occupies $17.3\%$ of the Fusion evaluation split and is
used unchanged for every compared assignment condition.

\section{Paired Test Set Uncertainty}
\label{sec:supp-paired-uncertainty}

The main Edge-wise and Structured affinity conditions are evaluated on paired samples.
For a metric $q$, let
$d_i=q_i^{\mathrm{Structured}}-q_i^{\mathrm{Edge}}$, and let $\Delta$ denote
the corresponding aggregate difference reported in the main paper.  We
resample the paired indices with replacement and compute the mean difference
for each of $10{,}000$ replicates.  The centered bootstrap deviations are
added to $\Delta$ to obtain a 95\% interval using seed 20260729.  Each interval quantifies sampling variation over the test set for jointly
valid models.

\begin{table}[t]
\centering
\small
\setlength{\tabcolsep}{5.0pt}
\begin{tabular*}{\columnwidth}{@{\extracolsep{\fill}}lr@{}}
\toprule
Metric & \shortstack{$\Delta={}$Structured $-$ Edge-wise\\(95\% paired bootstrap CI)} \\
\midrule
Seg. IoU$\uparrow$ & $+0.0017\;[-0.0029,\,+0.0062]$ \\
Fragmentation count$\downarrow$ & $-13.68\;[-15.98,\,-11.66]$ \\
Solid IoU$\uparrow$ & $+0.0277\;[+0.0196,\,+0.0358]$ \\
\bottomrule
\end{tabular*}
\caption{Paired test-sample uncertainty for Structured relative to Edge-wise affinities.  Each row reports $\Delta$ followed by its 95\% interval; negative differences are favorable for downward metrics.}
\label{tab:supp-paired-uncertainty}
\end{table}

\section{Structured Objective Ablation}
\label{sec:supp-structured-ablation}

The three removal conditions start from the same edge-wise affinity model, use
the same candidate graph and frozen encoder features, and follow the same
12-epoch affinity-stage training budget and validation adjusted Rand index (ARI)
checkpoint rule.  All other settings and supervision targets are held fixed.
Table~\ref{tab:supp-structured-ablation} reports the metric change from
removing each term relative to the matched all-terms model.

\begin{table}[t]
\centering
\small
\setlength{\tabcolsep}{1.7pt}
\begin{tabular*}{\columnwidth}{@{\extracolsep{\fill}}lrrrrr@{}}
\toprule
Removed term & $\Delta$ARI & \shortstack{$\Delta$Seg.\\IoU} & $\Delta$Frag. & $\Delta$Count & $\Delta$Merge \\
\midrule
Scaffold & $-0.0026$ & $-0.0027$ & $+10.46$ & $+27.78$ & $-0.0039$ \\
Split & $-0.0277$ & $-0.0090$ & $+40.28$ & $+102.16$ & $-0.0153$ \\
Merge & $-0.0013$ & $-0.0142$ & $-2.67$ & $-5.49$ & $+0.0096$ \\
\bottomrule
\end{tabular*}
\caption{Matched affinity-stage leave-one-out effects, reported as ablated minus all-terms control (all-terms control: ARI $0.8127$, Seg.\ IoU $0.8534$, Frag.\ $3.41$, Count MAE $5.81$, Merge $0.0545$). Positive changes are unfavorable for fragmentation count, count error, and merge impurity.}
\label{tab:supp-structured-ablation}
\end{table}

Removing the scaffold or split term increases fragmentation count and count
error, with the latter producing the larger change.  Removing the merge term
makes the partition merge more aggressively: fragmentation count and
count error decrease, but Seg. IoU falls and merge impurity rises.  The
diagnostics therefore distinguish a genuine reduction in splits from a
degenerate reduction obtained by merging points across elements.

\section{Candidate Graph Coverage}
\label{sec:supp-candidate-coverage}

Candidate coverage is measured before affinity training.  Reachability is the
fraction of annotated elements whose 6-neighbor support components lie in one
connected component of the candidate graph.  ``All elements reachable'' requires this
condition for every annotated element in a shape.  A cross-element candidate
has endpoints with different reference element labels and must subsequently
receive repulsive affinities.  These are graph statistics, not trained
partition results.

\begin{table}[h]
\centering
\small
\setlength{\tabcolsep}{2.3pt}
\begin{tabular*}{\columnwidth}{@{\extracolsep{\fill}}lrrrr@{}}
\toprule
Graph & Edges & Elem.$\uparrow$ & All$\uparrow$ & Cross$\downarrow$ \\
\midrule
6-neighbor & 5,279 & 19.11\% & 13.78\% & \textbf{3.02\%} \\
18-neighbor & 11,473 & 45.28\% & 39.54\% & 4.44\% \\
26-neighbor & 13,376 & 52.01\% & 44.90\% & 5.60\% \\
Radius 2.5 & 32,962 & 90.55\% & 86.22\% & 7.37\% \\
\textbf{Radius 3.5} & 60,728 & 98.15\% & 95.92\% & 9.20\% \\
Radius 4.5 & 110,966 & \textbf{99.24\%} & \textbf{98.21\%} & 10.92\% \\
\bottomrule
\end{tabular*}
\caption{Candidate-graph calibration on a training-side split.  Elem.\ and All
denote per-element reachability and the fraction of shapes in which all
annotated elements are reachable; Cross is the fraction of candidates spanning
different elements.  Radius 3.5 captures most reachable elements without the
graph growth of Radius 4.5.  On the complete Fusion 360 Gallery test split, it makes
98.38\% of annotated elements eligible for scaffold reconnection.}
\label{tab:supp-candidate-coverage}
\end{table}

\section{Limitations and Future Work}

Equation~\eqref{eq:supp-observable-support} defines the observable scope: an
operation that leaves no sampled boundary points on the final surface cannot be
recovered from XYZ samples alone.  Heavily trimmed support
can also leave profile geometry underconstrained, and equivalent frames or
execution orders may realize the same solid.  Element-level
metrics consequently evaluate agreement with the annotated decomposition,
while final-solid metrics separately test executable geometry; developing
decomposition-invariant element metrics remains an open direction.  The current
formulation covers sketch-extrude constructions; extending construction element
recovery to broader CAD operations such as revolve, sweep, loft, fillet, and
chamfer remains future work.

\section{Partition Backends and Test-Set Radius Sweep}

\paragraph{Comparison of graph-partitioning backends.}
To verify that the structured affinity objective is not tied to a single solver and to contextualize our choice of Mutex Watershed (MWS), we evaluate MWS, full-graph Multicut ($r=3.5$), and Lifted Multicut \citep{DBLP:conf/iccv/KeuperLBLBA15} ($r=2.5$ base graph with $(2.5,3.5]$ lifted edges, solved with GAEC+KL using raw predicted logits and no ground-truth tuning) on identical affinities across all $1{,}108$ Fusion 360 Gallery test shapes. As shown in Table~\ref{tab:supp-backends}, structured supervision reduces fragmentation by $83.7\%$--$85.0\%$ across every backend, and MWS achieves the lowest fragmentation among the structured-affinity solvers ($2.67$ vs.\ $2.85$ and $3.00$) while prioritizing strong attractive and repulsive decisions consistent with our critical-relation learning.

\begin{table}[t]
\centering
{
\small
\setlength{\tabcolsep}{3.5pt}
\begin{tabular*}{\columnwidth}{@{\extracolsep{\fill}}lccc@{}}
\toprule
Backend & Edge-wise$\downarrow$ & Structured$\downarrow$ & Drop$\uparrow$ \\
\midrule
\textbf{MWS} & \textbf{16.35} & \textbf{2.67} & $83.7\%$ \\
Multicut ($r=3.5$) & 18.96 & 2.85 & $85.0\%$ \\
Lifted Multicut & 19.24 & 3.00 & $84.4\%$ \\
\bottomrule
\end{tabular*}
}
\caption{Support-partitioning backends evaluated on identical predicted affinities over all $1{,}108$ Fusion 360 Gallery test models. Structured supervision reduces fragmentation by $>83\%$ across every backend, with MWS achieving the lowest fragmentation under structured affinities.}
\label{tab:supp-backends}
\end{table}

\paragraph{Test-set candidate-graph radius sweep.}
Complementing the training-calibration curve in the main paper, Table~\ref{tab:supp-test-radius} reports same-element reachability over all $2{,}586$ reference elements in the Fusion 360 Gallery test split. Because voxel offsets change discretely on the $64^3$ lattice, reachability rises sharply up to $r=3.5$ ($98.38\%$) and saturates thereafter ($99.07\%$ at $r=5.0$ at $2.2\times$ the edge budget).

\begin{table}[t]
\centering
{
\small
\setlength{\tabcolsep}{3.0pt}
\begin{tabular*}{\columnwidth}{@{\extracolsep{\fill}}cccc@{}}
\toprule
$r$ (vox.) & Reachable$\uparrow$ & Mean edges & Cross-edges \\
\midrule
2.5 & 91.38\% & 33,167 & 8.16\% \\
3.0 & 97.06\% & 45,819 & 9.02\% \\
\textbf{3.5} & \textbf{98.38\%} & \textbf{61,060} & \textbf{10.03\%} \\
4.0 & 98.88\% & 80,749 & 10.88\% \\
4.5 & 98.96\% & 111,655 & 11.78\% \\
5.0 & 99.07\% & 134,839 & 12.70\% \\
\bottomrule
\end{tabular*}
}
\caption{Full Fusion 360 Gallery test-set candidate-graph coverage ($2{,}586$ reference elements across $1{,}108$ models) across discrete voxel lattice radii. Reachability rapidly saturates around $r=3.5$ while candidate edges grow steeply beyond it.}
\label{tab:supp-test-radius}
\end{table}

\section{Error Analysis and Component Interventions}

\paragraph{Merge-error localization and CAD impact.}
On the $1{,}108$ Fusion 360 Gallery test models, $56.55\%$ of newly introduced merge-error voxels under structured supervision lie within $2$ voxels of an element-contact boundary (a region containing only $12.55\%$ of valid surface voxels). Typical contamination among impure supports remains small (median $3.23\%$, IQR $[0.57\%, 19.75\%]$). Among the $685$ shapes whose merge impurity increases relative to edge-wise supervision, $670$ jointly valid models still gain $+2.97$ pp in solid IoU ($95\%$ bootstrap CI $[1.93, 4.04]$), with $9$ shapes regaining valid CAD execution versus $3$ losing validity.

\paragraph{Invalid execution breakdown and executable parameters.}
Across $1{,}097$ transform-recoverable Fusion 360 requests (excluding $11$ test shapes lacking recoverable target-frame transforms across all methods), all $7$ invalid executions ($0.64\%$) occur during profile extraction: $4$ degenerate loops, $2$ border-truncated profiles, and $1$ invalid self-intersecting loop. Stratifying by source profile topology shows a slightly higher invalid ratio on models containing inner holes ($5/444 = 1.13\%$) than on hole-free models ($2/653 = 0.31\%$). Direct evaluation of executable parameters on Fusion 360 Gallery yields $77.94\%$ profile-region IoU, $0.0528$ extent $\ell_1$ error, $79.43\%$ Boolean operation accuracy, and $73.14\%$ pairwise execution-order accuracy. Table~\ref{tab:supp-interventions} further isolates the impact of profile completion and Boolean operation prediction via paired frozen-weight interventions.

\begin{table}[t]
\centering
{
\small
\setlength{\tabcolsep}{3.0pt}
\begin{tabular*}{\columnwidth}{@{\extracolsep{\fill}}lcc@{}}
\toprule
Intervention (vs.\ matched control) & $\Delta$IoU (pp) & $\Delta$IR (pp) \\
\midrule
Bypass completion residual & $-6.29$ & $+13.70$ \\
All-Add operations (full split) & $-2.38$ & $0.00$ \\
All-Add operations (mixed-op) & $-6.06$ & -- \\
\bottomrule
\end{tabular*}
}
\caption{Paired frozen-weight interventions on Fusion 360 Gallery, reported as changes relative to each intervention's matched full-model control ($\Delta$IoU over jointly valid models and $\Delta$IR over all evaluated requests, following the paired-delta convention of Table~\ref{tab:supp-structured-ablation}). Both cross-sectional profile completion and Boolean-operation prediction contribute substantially to final solid accuracy and execution validity.}
\label{tab:supp-interventions}
\end{table}

\section{Perturbation Robustness and Real Depth Scans}

\paragraph{Perturbation protocol on Fusion 360 Gallery.}
We evaluate perturbation robustness on a deterministically sampled subset of $128$ Fusion 360 test shapes under isotropic Gaussian noise ($\sigma\in\{0.05h, 0.10h\}$, $h$: $64^3$ voxel width), local planar patch dropout ($1\%$ and $3\%$ missing points, resampled to $8{,}192$ without hole filling), or $1\%$ uniform bounding-box outliers. Our method and Point2Cyl (published checkpoint, $512^3$ marching-cubes implicit-field pipeline with GT-assisted assembly rather than Table~1's CAD-Diffuser sketch conversion) are compared via shared $256^3$ voxel-occupancy IoU without ICP or mesh repair. Table~4 of the main paper reports per-method valid means ($+23.2$ to $+40.0$ pp gains under perturbations); on jointly valid models, paired gains range from $+23.9$ to $+39.6$ pp across Gaussian noise ($0.05h$), missing points ($3\%$), and outliers ($1\%$), with smaller relative degradation under $1\%$ outliers ($+9.82$ pp clean-to-outlier retention advantage, $95\%$ CI $[3.50, 16.67]$).

\paragraph{Real MVTec ITODD depth scans.}
To evaluate transfer to real sensor geometry, we test on isolated industrial parts from MVTec ITODD \citep{drost2017itodd} back-projected from visible depth masks and normalized purely from observed XYZ coordinates, without ground-truth construction labels or ICP alignment. Both our method and Point2Cyl (default all-Add prediction) are evaluated against the reference CAD surfaces using $8{,}192$-point bidirectional squared $\ell_2$ Chamfer distance ($\times10^3$). Our method recovers executable Open CASCADE solids directly from the real depth scans and lowers median CD by $87.5\%$ ($6.57$ vs.\ $52.38$) relative to Point2Cyl.

\end{document}